\pdfoutput=1
\documentclass[letterpaper]{article} %
\usepackage{aaai2027}  %
\usepackage[hyphens]{url}  %
\usepackage{graphicx} %
\usepackage{natbib}  %
\usepackage{caption} %
\usepackage{algorithm}
\usepackage{algorithmic}
\usepackage{amsfonts}
\usepackage{newfloat}
\usepackage{listings}
\DeclareCaptionStyle{ruled}{labelfont=normalfont,labelsep=colon,strut=off} %
\floatstyle{ruled}
\newfloat{listing}{tb}{lst}{}
\floatname{listing}{Listing}

\usepackage{booktabs}
\usepackage{fontawesome5} %
\usepackage{amsmath}

\newif\ifextended
\extendedtrue
\ifextended
\usepackage{amssymb}
\usepackage{amsthm}
\newtheorem{theorem}{Theorem}
\newtheorem{proposition}{Proposition}
\usepackage{float} %
\fi

\title{Decomposing Language Priors and Visual Contributions in 3DQA: Where Do Answers Come From?}
\author{Haodi Weng, Jingyao Zheng, Lik-Hang Lee}
\affiliations{The Hong Kong Polytechnic University}

\begin{document}

\maketitle

\begin{abstract}
Aggregate accuracy in 3D question answering (3DQA) obscures how models use language and visual inputs. We separate evidence at three scopes. At the dataset level, independent of any model, a coarse lexical prior reaches 14.2 refined exact match on Real-3DQA, a filtered subset of SQA3D, close to the 15.7 of a learned text-only classifier. Yet the prior answers 153 questions that the classifier misses, showing why benchmark screening should examine which questions each baseline answers correctly. Within one model, we introduce ATOM, whose language, point-only, image-only, and joint-input branches contribute additively to each answer logit, and screen these readouts for collapse, prior alignment, and agreement with human judgments. Among ATOM's visual branches, removing the joint-input branch produces the largest observed accuracy loss, including when branch sizes are matched. Across ATOM, DSPNet, and Chat-Scene, fully replacing image-stream features with noise reduces accuracy more than fully replacing point-stream features. This intervention measures sensitivity to the two input streams within the SQA3D benchmark family.

\end{abstract}

\begin{links}
    \link{\faGithub\ Code}{github.com/Victorvv-1024/ATOM}
    \link{\raisebox{-0.15em}{\includegraphics[height=0.95em]{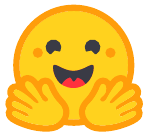}}\ Datasets}{hf.co/datasets/VictorWvv/ATOM-3DQA}
\end{links}
\section{Introduction}\label{sec:intro}

Embodied multimodal intelligence, where agents perceive and reason about physical environments through multiple sensory modalities, has become a rapidly advancing research frontier. 3D Question Answering (3DQA) is an integral part of this pursuit, serving downstream applications in robotics~\citep{zhen20243d, song2025robospatial}, immersive interaction~\citep{ding2025rag}, and autonomous navigation~\citep{qian2024nuscenes, marcu2024lingoqa}. In response, existing work has predominantly focused on engineering stronger cross-modal fusion~\citep{luo2025dspnet, mo2024bridging} or leveraging multimodal Large Language Models (LLMs)~\citep{hong20233d, huang2023embodied, zemskova20253dgraphllmcombiningsemanticgraphs} to push accuracy on standard benchmarks.

While benchmark accuracy has risen steadily, it is unclear how much of this progress reflects genuine 3D understanding. Recent work has shown
that an LLM fine-tuned on text-only question--answer pairs,
without any 3D input, can match its 3D-aware
counterpart~\citep{ma20263dlargelanguagemodels}, and that a substantial
fraction of correct predictions rely on shortcuts rather than spatial
reasoning~\citep{huang2025unveilingmist3dvisionlanguage}. But even
after accounting for language priors, a deeper question persists: when a model does rely on visual evidence, does its
prediction depend more on point-cloud features or on image features?
Current architectures fuse all modalities before prediction, so this question cannot be answered by inspecting the prediction itself.

\begin{figure*}[t]
    \centering
    \includegraphics[width=\textwidth]{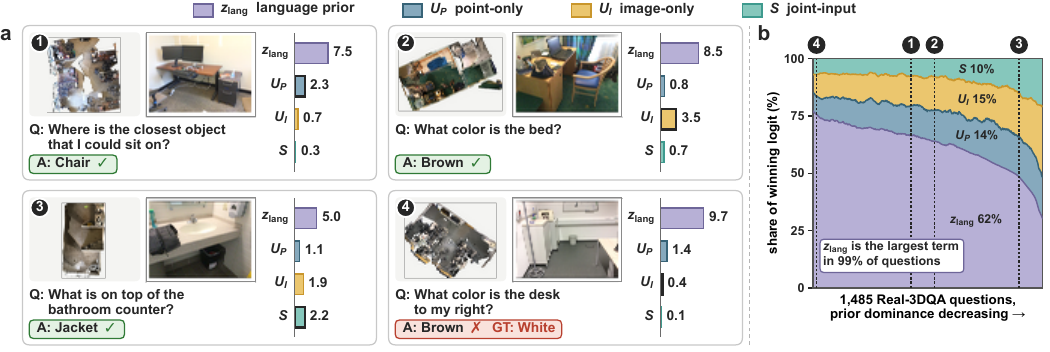}
    \caption{Where do answers come from in 3DQA?
    (a)~Per-sample prediction decomposition on Real-3DQA: each bar is one branch's centered logit for the predicted answer, exact by construction; a black outline marks the branch expected for the question type. The dominant visual branch matches the question type in correct predictions (examples 1–3); in the failure case (example 4) the prior dominates while $U_I$, expected for a color question, contributes negligibly.
    (b)~The same decomposition across all questions, sorted by decreasing prior dominance; dashed lines mark examples 1–4. The language prior (purple) is the largest single term of the winning logit, and $S$ has the smallest mean share (10\%).}
    \label{fig:teaser}
\end{figure*}

Figure~\ref{fig:teaser} illustrates why the question requires more than a single accuracy score. On Real-3DQA~\citep{ma20263dlargelanguagemodels}, the language branch often assigns the largest centered logit to ATOM's predicted answer. Yet the branch that scores this answer highest need not be the one that separates it from its closest competitor. Among correct predictions, the language branch contributes the largest centered winning-class score in 99.2\% of cases, while a visual branch contributes most to the winner--runner-up margin in 77.5\%. The latter proportion falls to 57.0\% among errors.

ATOM makes these quantities observable by summing the logits of four branches. One branch uses language alone. The three visual branches receive point features, image features, or both, with the question guiding visual pooling. Their outputs give an exact decomposition of each candidate answer's score. We screen these outputs for branch collapse, alignment with a blind classifier, and agreement with human judgments before interpreting them. 

We report evidence at three scopes and keep them separate: dataset findings that do not depend on ATOM (Level~1 of the experiments), readouts internal to ATOM (screening and Level~2), and cross-model sensitivity under a single feature intervention (Level~2). Our contributions follow these scopes:
\begin{itemize}
    \item \textbf{Dataset (independent of ATOM).} On Real-3DQA, a coarse lexical prior correctly answers 153 questions missed by a learned blind classifier. Comparing question-level coverage reveals residual shortcuts that a single blind score obscures.
    
    \item \textbf{Instrument.} We introduce ATOM, an additive architecture whose per-branch logits are readable as contributions from language-only, point-only, image-only, and joint-input pathways. We show that exact additive accounting is not sufficient for interpretation and propose a failure-mode-aware screening protocol covering branch collapse, prior contamination, and semantic incoherence.
    
    \item \textbf{ATOM-internal readouts.} Within ATOM, removing the joint-input branch produces the largest observed loss among visual branches. These readouts are conditioned on ATOM's architecture.

\item \textbf{Cross-model sensitivity.} Across ATOM, DSPNet, and Chat-Scene, full replacement of image-stream features reduces accuracy more than full replacement of point-stream features. Partial replacement yields model-dependent orderings.
\end{itemize}

\section{Related Work}\label{sec:related}
\paragraph{3D question answering.}
Existing 3DQA methods fall into two families. Task-specific specialists
fuse point cloud and image features through cross-modal
attention~\citep{azuma2022scanqa, ma2022sqa3d, zhu20233d,
man2024situational, mo2024bridging, luo2025dspnet}. 3D LLMs instead reframe the task as instruction following, projecting 3D
features into an LLM via object-centric
representations~\citep{hong20233d, huang2023embodied, huang2024chat}, position-aware video~\citep{zheng2025video}, or BEV-augmented frames~\citep{qi2025gpt4scene}. Both families fuse modalities before prediction, whether through a shared classifier or through autoregressive decoding over interleaved tokens, so their fused representations entangle the two visual streams, and how much a given answer draws on point-stream versus image-stream features cannot be read from the model itself. \citet{wang20253d} add to this concern: a 2D VLM operating on multi-view images alone, with no point cloud input, surpasses all point-based specialists on SQA3D~\citep{ma2022sqa3d}, which raises the question of whether the 3D pipeline contributes at all. ATOM exposes these pathway-specific logit terms at the level of
individual predictions.

\paragraph{Language shortcuts in 3D question answering.} 
Recent diagnostic studies show that existing benchmarks overestimate real 3D understanding. Through object-centric evaluation, \citet{huang2025unveilingmist3dvisionlanguage} find that grounding and QA coherence remain fragile across current 3D vision-language models, and that adding an LLM improves QA without improving grounding. \citet{ma20263dlargelanguagemodels} further demonstrate that a
language model fine-tuned on text-only question--answer pairs, without
any 3D input, can match its 3D-aware counterpart on SQA3D~\citep{ma2022sqa3d}, and
introduce a debiased evaluation split that filters
3D-independent questions. These studies establish that language priors
inflate benchmark scores, but treat visual evidence as a monolithic
category. A finer-grained question remains: when a model does rely on
vision, does it depend on point-stream or image-stream features? We address
both levels: quantifying the scope of the language prior through
blind signal decomposition, and decomposing the visual residual into
point-only, image-only, and joint-input terms.

\paragraph{Multimodal attribution.}
\looseness=-1 Post-hoc attribution methods such as gradient-based
saliency~\citep{selvaraju2017grad}, attention
rollout~\citep{abnar2020quantifying}, and
SHAP~\citep{lundberg2017unified} highlight which input tokens
influenced a prediction, but in fused architectures they operate on
representations that entangle the two visual streams, so the
separate contributions of the point and image streams cannot be
read from the model itself. Diagnostic tests of cross-modal
interaction~\citep{hessel2020does} and sample-level interaction
estimators~\citep{yang2025efficient, liang2023quantifying} measure
interaction strength without decomposing individual predictions
into per-pathway terms, and estimate these quantities from data; we
take the complementary route of enforcing pathway separation at the
level of inputs: isolating each modality at construction time and
summing per-branch logits makes the decomposition exact by
architecture rather than estimated post hoc.

Ensemble debiasing in 2D VQA pairs the main model with a bias-only
branch that absorbs the language prior---down-weighting
prior-consistent samples~\citep{cadene2019rubi},
regularizing by ensemble~\citep{clark2019donteasywayout}, or
subtracting the bias effect at test time~\citep{niu2021counterfactual}. Our language-prior branch
is such a bias branch, repurposed: where these methods keep the
visual side monolithic and discard the prior, we retain it as a
readable per-sample term and decompose the visual residual into
point-stream, image-stream, and joint-input logits; externalizing the prior reduces the visual branches' incentive
to encode it, a property we measure rather than assume.
Real-3DQA~\citep{ma20263dlargelanguagemodels} acts instead at the
benchmark level, a dataset-side treatment our model-internal readout complements.

\begin{figure}[t]
    \centering
    \includegraphics[width=\linewidth]{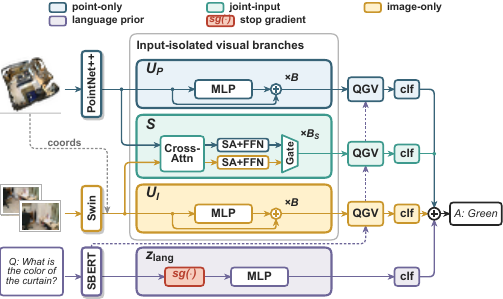}
    \caption{The point cloud, multi-view images, and the situated question
        are encoded by modality-specific encoders. 
        Three input-isolated visual branches receive point features~($U_P$),
        image features~($U_I$), or both~($S$).
        A language prior branch with stop-gradient~($z_{\mathrm{lang}}$)
        absorbs question priors.
        Question-guided visual pooling~(QGV) lets language direct
        attention without a direct language residual to the classifiers.
        All four logit vectors are summed additively, enabling
        exact per-branch logit accounting.}
    \label{fig:framework}
\end{figure}

\section{Method}\label{sec:method}

\paragraph{Task formulation.}
Given a 3D scene $\mathcal{S} = (\mathbf{P},\,\mathbf{I})$ represented by a point cloud $\mathbf{P}\!\in\!\mathbb{R}^{N\times 6}$ (xyz coordinates and RGB color) and $V$ posed RGB images $\mathbf{I}=\{I_v\}_{v=1}^{V}$ ($I_v\!\in\!\mathbb{R}^{3\times H\times W}$), together with a natural language question $q$ and a situation description $s$ (encoding the agent's position and orientation), 3D Question Answering (3DQA) predicts an answer $y$ from a fixed vocabulary $\mathcal{Y}$ of $C$ candidates. Since every model component consumes $s$ and $q$ jointly, we write
$q$ hereafter for their concatenation.

\paragraph{Partial information decomposition.} PID~\citep{williams2010nonnegative} partitions the information that two sources carry about a target into \emph{unique}, \emph{redundant}, and \emph{synergistic} components.
We borrow this taxonomy to name our visual branches: the point-only branch ($U_P$), the image-only branch ($U_I$), and the joint-input branch ($S$), but we do not estimate PID quantities. Our architecture enforces input isolation, not information-theoretic identities.

\subsection{Architecture}\label{sec:arch}
Figure~\ref{fig:framework} illustrates the full pipeline.
We first extract per-point 3D and 2D features alongside question token features (\textbf{source extraction}).
Three input-isolated visual branches then refine modality-specific representations, which are pooled via question-guided visual pooling (\textbf{QGV}) and classified independently.
A fourth branch predicts from the question alone, absorbing the answer prior so that the visual branches show reduced measured prior alignment.
All four branch logits are summed to form the final prediction:
\begin{equation}\label{eq:zf}
\begin{aligned}
  &\mathbf{z}_f
    = \mathbf{z}_{\text{lang}}
     + \mathbf{z}_{U_P}
     + \mathbf{z}_{U_I}
     + \mathbf{z}_{S}, \\
  &p(y \mid \mathcal{S}, q)
    = \operatorname{softmax}(\mathbf{z}_f).
\end{aligned}
\end{equation}
The visual branches share the same text encoder and the same aggregation rule, and differ in input tokens and branch bodies.

\paragraph{Source extraction.}
Three modality-specific encoders extract features in their native dimensions, each projected into a shared $D$-dimensional space via a learned linear layer.
 
\emph{3D encoder.}
A PointNet++~\citep{qi2017pointnet++} backbone, initialized from pretrained VoteNet~\citep{qi2019deep}, processes the raw point cloud $\mathbf{P}$ through set abstraction and feature propagation layers, subsampling $N$ points to $N_p$ seed points with features of dimension~$D_P$.
A projection $\phi_P\!: \mathbb{R}^{D_P}\!\to\!\mathbb{R}^{D}$ maps these to the shared space, yielding per-point 3D representations $\mathbf{F}^{3D}\!\in\!\mathbb{R}^{N_p\times D}$.

\emph{2D encoder.}
A \textit{frozen} Swin-B~\citep{liu2021swin} extracts dense feature maps of dimension~$D_I$ from each posed view $I_v$.
For every 3D seed point, we project it onto the $V$ views using known camera intrinsics and extrinsics, discard depth-occluded projections, and nearest-neighbor-sample the image feature at each visible location, averaging across views for multi-view-visible points (zero vector where no view is visible).
A projection $\phi_I\!: \mathbb{R}^{D_I}\!\to\!\mathbb{R}^{D}$ produces per-point 2D representations $\mathbf{F}^{2D}\!\in\!\mathbb{R}^{N_p\times D}$, spatially aligned with~$\mathbf{F}^{3D}$: each row corresponds to the same seed point.
This view aggregation is parameter-free and question-agnostic, unlike the question-conditioned view selection of~\citet{luo2025dspnet}; this keeps the image stream independent of the question.

\emph{Text encoder.}
A sentence transformer (SBERT)~\citep{reimers2019sentence} encodes the concatenation of the situation description $s$ and question $q$ into token-level features of dimension~$D_T$.
A projection $\phi_T\!: \mathbb{R}^{D_T}\!\to\!\mathbb{R}^{D}$ produces question tokens $\mathbf{Q}\!\in\!\mathbb{R}^{L\times D}$, where $L$ is the token count, and their mean pool $\mathbf{q}_{\text{global}}\!=\!\frac{1}{L}\sum_{l}\mathbf{Q}_l \in\!\mathbb{R}^{D}$.

\paragraph{Input-isolated branches.}
Each visual branch $n \in \{U_P,\, U_I,\, S\}$ operates on a restricted input $\mathbf{X}_n$:
\begin{equation}\label{eq:branches}
  \mathbf{H}_n = g_n(\mathbf{X}_n), \quad
  \mathbf{X}_n =
  \begin{cases}
    \mathbf{F}^{3D}                              & n = U_P, \\
    \mathbf{F}^{2D}                              & n = U_I, \\
    (\mathbf{F}^{3D},\,\mathbf{F}^{2D})         & n = S.
  \end{cases}
\end{equation}
A branch body $g_n$ refines the input into token-level features $\mathbf{H}_n \in \mathbb{R}^{N_p \times D}$.

\emph{Point-only and image-only branches.}
$g_{U_P}$ and $g_{U_I}$ share the same architecture with independent parameters: a stack of $B\!=\!2$ pre-norm residual MLP blocks, each expanding to a $2D$ hidden dimension with GELU and adding back through a residual connection.
The branch output is $\mathbf{H}_n \in \mathbb{R}^{N_p\times D}$.

\emph{Joint-input branch.}
$g_S$ receives both modalities and is the only branch positioned to
model their interaction.
We therefore use symmetric co-attention layers.
Let $(\mathbf{p}^{(0)},\,\mathbf{i}^{(0)}) = (\mathbf{F}^{3D},\,\mathbf{F}^{2D})$.
Each layer~$l$ performs bidirectional cross-attention, per-stream self-attention, and a feed-forward network, all with pre-norm residual connections:
\begin{align}
  \tilde{\mathbf{p}}^{(l)} &= \mathbf{p}^{(l-1)} + \operatorname{CrossAttn}\!\bigl(\operatorname{LN}(\mathbf{p}^{(l-1)}),\;\mathbf{i}^{(l-1)}\bigr), \label{eq:coattn_p} \\
  \tilde{\mathbf{i}}^{(l)} &= \mathbf{i}^{(l-1)} + \operatorname{CrossAttn}\!\bigl(\operatorname{LN}(\mathbf{i}^{(l-1)}),\;\mathbf{p}^{(l-1)}\bigr), \label{eq:coattn_i}
\end{align}
where both cross-attentions read from the \emph{same pre-update} tensors $\mathbf{p}^{(l-1)}, \mathbf{i}^{(l-1)}$, making the layer order-independent.
Self-attention and FFN follow identically for each stream (pre-norm residual connections).
After $B_S\!=\!2$ layers, an adaptive per-point gate fuses the two streams:
\begin{equation}\label{eq:gate}
\begin{aligned}
  \boldsymbol{\alpha}
    &= \sigma\!\bigl(\operatorname{MLP}([\mathbf{p}^{(B_S)};\,\mathbf{i}^{(B_S)}])\bigr)
    \in(0,1)^{N_p\times D}, \\
  \mathbf{H}_S
    &= \operatorname{LN}\!\bigl(
        \boldsymbol{\alpha}\!\odot\!\mathbf{p}^{(B_S)}
        + (1\!-\!\boldsymbol{\alpha})\!\odot\!\mathbf{i}^{(B_S)}
      \bigr),
\end{aligned}
\end{equation}
where $[\,\cdot\,;\,\cdot\,]$ denotes concatenation along the feature axis and $\sigma$ is the sigmoid function.

\paragraph{Question-guided visual pooling (QGV).}
Each branch's token features $\mathbf{H}_n\!\in\!\mathbb{R}^{N_p\times D}$ are pooled by cross-attention, with question tokens as queries and branch features as keys and values:
\begin{equation}\label{eq:qgv}
  \mathbf{A}_n = \operatorname{softmax}\bigl(\mathbf{Q}W_Q^{(n)}(\mathbf{H}_n W_K^{(n)})^{\!\top}\!/\!\sqrt{D}\bigr)\mathbf{H}_n W_V^{(n)}
\end{equation}
where $W_Q^{(n)}, W_K^{(n)}, W_V^{(n)} \!\in\! \mathbb{R}^{D\times D}$ are per-branch learnable projections.
An FFN refines the attended tokens, and attention-weighted flat pooling~\citep{yu2019deep} reduces them to $\mathbf{v}_n = \operatorname{AttFlat}(\mathbf{A}_n) \in \mathbb{R}^D$.
 
Critically, no language residual is added: the classifier receives
$\mathbf{v}_n$ alone, a weighted sum over visual value tokens, so
language controls \emph{which} visual evidence is aggregated but
cannot inject non-visual content into the classifier input.

\paragraph{Language prior branch.}
In parallel with the three visual branches, a text-only branch produces the prior logits:
\begin{equation}\label{eq:zlang}
  \mathbf{z}_{\text{lang}}
    = W_2^{(\text{lang})} \;\operatorname{GELU}\!\bigl(
        \operatorname{LN}(W_1^{(\text{lang})}\,\operatorname{sg}(\mathbf{q}_{\text{global}}))\bigr),
\end{equation}
where $W_1^{(\text{lang})}\!\in\!\mathbb{R}^{D\times D}$, $W_2^{(\text{lang})}\!\in\!\mathbb{R}^{C\times D}$, and $\operatorname{sg}(\cdot)$ denotes stop-gradient.
This branch sees no visual input and learns $p(y\!\mid\!q)$, the
answer prior conditioned on the full text input.
In the additive sum (Eq.~\eqref{eq:zf}), $\mathbf{z}_{\text{lang}}$ acts as a bias term: the visual logits $\mathbf{z}_{U_P}\!+\!\mathbf{z}_{U_I}\!+\!\mathbf{z}_S$ then represent evidence \emph{over} the prior, which is precisely the quantity the audit targets.

The stop-gradient confines the auxiliary prior loss
(Eq.~\eqref{eq:loss}) to the prior classifier, leaving the shared
text encoder optimized solely for visual grounding through the QGV
queries. \textbf{Appendix A} analyzes this gradient separation.

\paragraph{Visual branch classifiers and aggregation.}
Each visual branch's pooled representation is mapped to answer logits by a two-layer MLP classifier:
\begin{equation}\label{eq:clf}
  \mathbf{z}_n
    = W_2^{(n)} \;\operatorname{GELU}\!\bigl(\operatorname{LN}(W_1^{(n)}\,\mathbf{v}_n)\bigr)
    \;\in\mathbb{R}^{C},
\end{equation}
where $W_1^{(n)}\!\in\!\mathbb{R}^{D\times D}$ and $W_2^{(n)}\!\in\!\mathbb{R}^{C\times D}$.
All three visual classifiers are architecturally identical to the prior classifier (Eq.~\eqref{eq:zlang}) but have independent parameters.
The final prediction follows Eq.~\eqref{eq:zf}: the four branch logits---one prior, three visual---are summed and passed through softmax.
This additive structure is essential for attribution: $\mathbf{z}_f$ forms an additive cooperative game $v(S) = \sum_{j \in S} \mathbf{z}_j$ in which the Shapley value of each branch reduces to its own logit vector, because the marginal contribution is identical for every coalition order.
This identity certifies the arithmetic of the attribution, not its meaning: a collapsed or contaminated model yields equally exact Shapley values for a worthless decomposition.
Establishing that each term measures what its name claims is the role of the validity criteria (\textbf{Attribution Protocol}).

\paragraph{Training objective.}
We train with a cross-entropy loss on the aggregated logits, an auxiliary cross-entropy on the prior branch to accelerate prior absorption, and a divergence penalty on the visual branches:
\begin{equation}\label{eq:loss}
  \mathcal{L}
    = \operatorname{CE}(\mathbf{z}_f,\, y)
    + \alpha\,\operatorname{CE}(\mathbf{z}_{\text{lang}},\, y)
    + \lambda_{\text{div}}\,\mathcal{L}_{\text{div}}.
\end{equation}
The auxiliary term $\operatorname{CE}(\mathbf{z}_{\text{lang}},\,y)$ directly supervises the prior branch so it converges to $p(y\!\mid\!q)$ early in training, discouraging the visual branches from absorbing the prior themselves.
 
The divergence loss penalizes pairwise similarity between the class-centered \emph{visual} branch logits ($\bar{\mathbf{z}}_n$):
\begin{equation}\label{eq:div}
  \mathcal{L}_{\text{div}}
    = \frac{1}{K(K\!-\!1)}
      \sum_{i \neq j}
      \cos^2\!\bigl(\bar{\mathbf{z}}_i,\, \bar{\mathbf{z}}_j\bigr),
\end{equation}
where the mean is taken over the $C$ classes, $K\!=\!3$ is the number of visual branches, and $\mathbf{z}_{\text{lang}}$ is excluded because its role is prior absorption, not modality specialization.
Centering removes shared offsets that do not contribute to class discrimination; the squared cosine penalizes directional alignment of the discriminative components.

\subsection{Attribution Protocol}\label{sec:attribution}
\looseness=-1 The additive structure of Eq.~\eqref{eq:zf} yields three levels of readout, each answering a different question.
\textbf{Per-sample logit readout.}
The primary attribution is the logit vector $\mathbf{z}_n$ itself: it is branch $n$'s exact contribution to the predicted answer, readable without any approximation.
The per-sample bars in Figure~\ref{fig:teaser}a are the centered logits.
\textbf{Drop-branch (marginal contribution).}
To measure the contribution of a branch \emph{in the trained model}, we zero $\mathbf{z}_n$ at test time without retraining.
Because the remaining branches are unchanged, the per-question-type drop $\Delta\text{EM}_R$ reveals which branch is load-bearing for each question category, producing the per-type attribution heatmap (Figure~\ref{fig:qtype_ablation}).
\textbf{Retrain-LOO (architectural necessity).}
To test whether a branch is \emph{architecturally necessary}, we remove branch $n$ from the model and retrain from scratch.
The remaining branches can freely adapt to compensate for the missing branch.
If performance still drops, the removed branch carries information that no other branch recovers.
\textbf{Validity criteria.}
Before reading the instrument, we verify it against three failure modes, each measured by a dedicated metric.
(V1)~\emph{Collapse}: the visual branches converge to interchangeable predictors.
We measure mean pairwise cosine similarity $\rho$ of the softmax-normalized branch outputs.
(V2)~\emph{Prior contamination}: a visual branch encodes answer frequency rather than visual evidence.
We measure $R^2_{\mathrm{VIS}}$, the fraction of class-centered visual-branch logit variance explained by the blind model's logit direction; lower values indicate reduced measured prior alignment in the visual branches.
(V3)~\emph{Semantic incoherence}: branches route question types to the wrong modality.
We measure grounding coherence (GC), the question-weighted agreement between each type's empirically dominant branch and a human-elicited expected-modality map (full map and metric details in \textbf{Appendix~B}).
\section{Experiments}\label{sec:exp}
 
\paragraph{Benchmarks and metrics.}
\looseness=-1 We evaluate on two benchmarks built on ScanNet~\citep{dai2017scannet} scenes.
\textbf{SQA3D}~\citep{ma2022sqa3d} contains 33.4k situated QA pairs across 650 scenes, with $C\!=\!706$ answer candidates; we report EM@1 on the 3{,}519-question test split.
\textbf{Real-3DQA}~\citep{ma20263dlargelanguagemodels} derives a debiased
evaluation split from the SQA3D test set by filtering questions identified as answerable with text alone, leaving $N=1{,}485$ questions. We report EM@1, refined exact match (EM$_R$), and the Viewpoint Rotation Score (VRS): the mean, over $k\!=\!1,\ldots,4$, of the fraction of question groups in which the model correctly answers at least $k$ of the 4 viewpoint-rotated variants. Models are trained on the SQA3D training set and evaluated on both test sets without additional fine-tuning.

\paragraph{Implementation.}
We train for 12 epochs on $4{\times}$ RTX 4090 GPUs (per-GPU batch size 12) using AdamW (lr $10^{-4}$, weight decay $10^{-5}$) with cosine annealing.
Each scene is represented by $40$k FPS-sampled points and $V\!=\!20$ posed views resized to $224\!\times\!224$.
Loss weights are $\alpha\!=\!0.3$ (auxiliary prior) and $\lambda_{\mathrm{div}}\!=\!0.02$ (divergence penalty). 

\begin{table}[t]
\centering
\small
\setlength{\tabcolsep}{3.5pt}
\begin{tabular}{l c c ccc}
\toprule
 & & SQA3D & \multicolumn{3}{c}{Real-3DQA} \\
\cmidrule(lr){3-3} \cmidrule(lr){4-6}
Model & LLM & EM & EM & EM$_R$ & VRS \\
\midrule
3D-LLM                         & \checkmark & 47.8 &  7.5 & 10.4 &  9.6 \\
3D-LLM (Blind FT)$^\dagger$    & \checkmark & 49.2 & ---  & ---  & ---  \\
LEO                             & \checkmark & 49.4 & 14.3 & 19.1 & \underline{14.3} \\
LEO (Blind FT)$^\dagger$        & \checkmark & 50.2 & ---  & 13.6 & ---  \\
Chat-Scene                      & \checkmark & \underline{54.6} & 17.0 & 22.1 & 12.9 \\
Chat-Scene (Blind FT)$^\dagger$ & \checkmark & ---  & ---  & 14.4 & ---  \\
GPT4Scene                       & \checkmark & \textbf{60.6} & \textbf{33.1} & \textbf{36.9} & \textbf{18.2} \\
\midrule
DSPNet$^\ddagger$    & $\times$ & 48.7 & 17.9 & 18.8 & 8.7 \\
Blind (ours)         & $\times$ & 48.7 & 14.9 & 15.7 & 6.9 \\
ATOM (ours)          & $\times$ & 50.8 & \underline{23.3} & \underline{24.0} & 9.5 \\
\bottomrule
\end{tabular}
\caption{Results on SQA3D and Real-3DQA. Bold: best; underline: second best. $\dagger$\,Blind
fine-tuned variants from \citet{ma20263dlargelanguagemodels}.
$\ddagger$\,Evaluated using released weights.}
\label{tab:main}
\end{table}
 
\begin{figure}
    \centering
    \includegraphics[width=\linewidth]{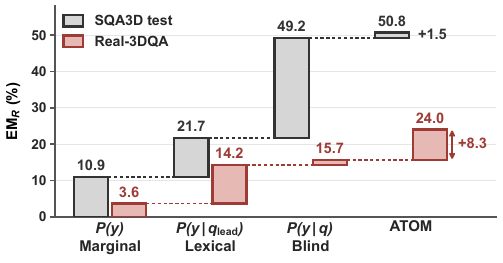}
     \caption{Text-only baselines and ATOM on SQA3D test and Real-3DQA (EM$_R$); each bar adds to the previous step, labels give cumulative scores.}
    \label{fig:waterfall}
\end{figure}
\subsection{Level~1: Dataset Prior Structure}\label{sec:prior}
\noindent\textbf{Decomposing the blind signal.}
We compare a chain of increasingly informed text-only baselines:
the training-set answer marginal $P(y)$; a coarse lexical prior
$P(y\mid q_{\mathrm{lead}})$, the training-set answer mode for the question's interrogative phrase
(e.g., \emph{how many}, \emph{what color}); and a two-layer blind
classifier $P(y\mid q)$ receiving the full question only. On SQA3D, text is nearly sufficient: $P(y\mid q)$ reaches 48.7~EM, matching blind fine-tuned LLMs~\citep{ma20263dlargelanguagemodels}
(Table~\ref{tab:main}), in line with their findings. 
However, this high blind accuracy requires no large
generative model. Figure~\ref{fig:waterfall} shows that vision buys only 1.5 more on this benchmark for ATOM. 
On Real-3DQA, debiasing collapses the marginal prior (10.9${\to}$3.6) and the full-question increment (+27.5${\to}$+1.5), but the lexical-type increment passes through largely intact: $P(y\mid q_{\mathrm{lead}})$ reaches 14.2~EM$_R$ against 15.7 for the learned blind model. Real-3DQA thus removes finer-grained textual predictability while leaving a coarse
type-to-answer regularity in place.

\noindent\textbf{The residual blind signal is not model-specific.}
Despite receiving the full situated question, blind fine-tuned LEO~\citep{huang2023embodied}
and Chat-Scene~\citep{huang2024chat} reach 13.6 and 14.4~EM$_R$ on Real-3DQA (Table~\ref{tab:main})---comparable to the lexical prior
(14.2), and below even our two-layer blind model (15.7). Agreement in aggregate score does not establish that these models make identical predictions, but it shows that neither access to the full question nor substantially greater model capacity yields a clear advantage over the coarse lexical prior. The residual type-to-answer shortcut is therefore a property of the benchmark distribution that is accessible across model families, rather than an artifact of a particular classifier head.

\noindent\textbf{Debiasing exposes a larger visual margin.}
On Real-3DQA, ATOM reaches 24.0~EM$_R$: 8.3 points over its
learned blind baseline and 5.2 above
DSPNet~\citep{luo2025dspnet}. Designed as an auditing instrument
rather than a leaderboard entry, ATOM nonetheless performs
competitively across all nine question types, trailing only
GPT4Scene in aggregate (\textbf{Appendix~C}). The visual margin expands from
1.5 points on SQA3D to 8.3 after debiasing, making Real-3DQA the
informative platform for studying visual pathway dependence. No
aggregate score, however, can identify \emph{which} modality
produced the margin---point features, image features, or their
joint processing; Level~2 addresses precisely that question.

\begin{figure}[t]
\centering
\includegraphics[width=\linewidth]{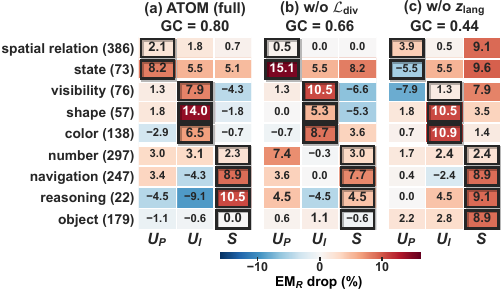}
\caption{Per-question-type branch readouts on Real-3DQA for three ATOM variants. Each cell gives the EM$_R$ drop when one branch's additive logit is zeroed at inference ($U_P$: point-only, $U_I$: image-only, $S$: joint-input); the largest drop in each row is printed in a larger font. Black outlines mark the human-expected branch; question counts are in parentheses.}
\label{fig:qtype_ablation}
\end{figure}

\begin{table}[t]
\centering
\small
\setlength{\tabcolsep}{4pt}

\begin{tabular}{l c c c c c}
\toprule
Variant & EM$_R$ & VRS & $\rho\,\downarrow$ & $R^2_{\mathrm{VIS}}\,\downarrow$ & GC\,$\uparrow$ \\
\midrule
Naive                                  & 19.7 & \textbf{12.2} & 0.944 & 0.783 & 0.46 \\

w/o $\mathcal{L}_{\mathrm{div}}$ & 22.7 & 9.5  & 0.617 & 0.190 & 0.66 \\
w/o $z_{\mathrm{lang}}$          & 23.2 & 8.2  & \textbf{0.015} & 0.560 & 0.44 \\
w/o both                               & 22.6 & 8.7  & 0.531 & 0.579 & 0.13 \\
ATOM (full)                            &\textbf{ 24.0} & 9.5  & 0.207 & \textbf{0.155} & \textbf{0.80} \\
\bottomrule
\end{tabular}
\caption{Component ablation. $\rho$ = branch similarity (V1), $R^2_{\mathrm{VIS}}$ = prior contamination (V2), GC = coherence with the human map (V3). Naive = question fed to every branch.}
\label{tab:ablation}
\end{table}

\begin{figure*}[t]
    \centering
    \includegraphics[width=\linewidth]{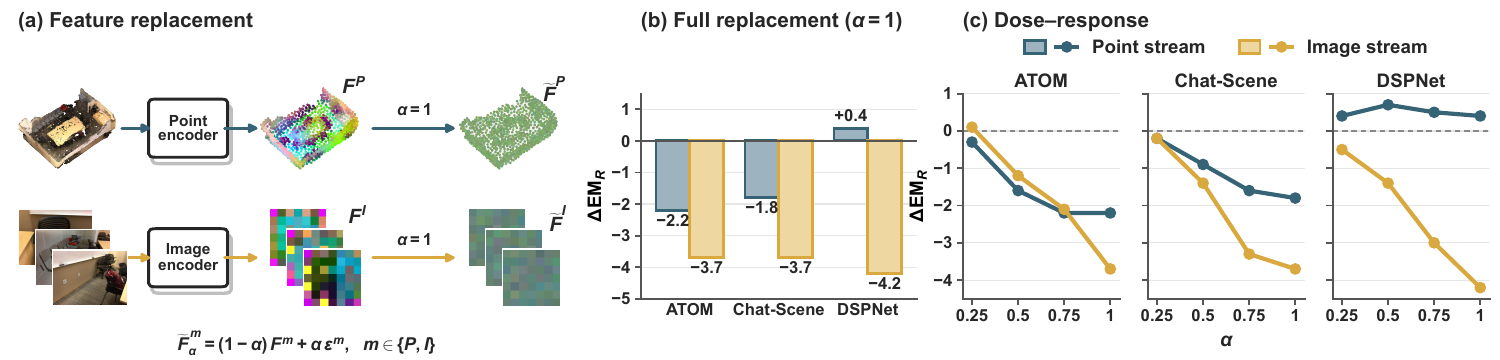}
    \caption{Symmetric feature-space interventions. 
    (a)~One modality feature tensor is mixed with
    statistics-matched noise at dose $\alpha$ while the other remains clean; $\alpha=1$ denotes full replacement. Colors: first three principal components of the clean features (image stream: each view's $7{\times}7$ Swin map, which ATOM replaces after sampling to points); replaced features use the same axes.
    (b)~At full replacement, all three models lose more $\mathrm{EM}_{R}$ when image-stream features are replaced than when point-stream features are.
    (c)~Dose--response curves; at partial doses the ordering varies by model, and DSPNet remains non-negative under point-stream noise.}
    \label{fig:corruption}
\end{figure*}

\subsection{Screening the Decomposition}\label{sec:validation}
\looseness=-1 We screen ATOM against the three validity criteria defined in the \textbf{Attribution Protocol} (Table~\ref{tab:ablation}). Each criterion targets one failure mode that would render the branch readout uninterpretable; clearing them is a necessary condition for interpretation. 

\noindent\textbf{The full model attains the strongest joint diagnostic profile.}
\looseness=-1 Branches are well separated ($\rho = 0.207$; V1); the measured blind-prior direction explains only $15.5\%$ of visual-branch logit variance (V2); and per-type attribution agrees with the human-elicited modality map (GC $= 0.80$; V3).
Figure~\ref{fig:qtype_ablation}a shows the per-type contribution profiles, measured as the EM$_R$ drop when each branch's additive logit is zeroed at inference; black outlines mark the human-expected branch. In eight of nine question types the largest contribution falls inside the outline: appearance types on $U_I$, layout types on $U_P$, joint-evidence types on $S$. The single miss is number, whose contribution spreads almost evenly across the three branches rather than concentrating on the expected $S$.

\noindent\textbf{The naive design collapses from the first epoch.}
\looseness=-1 The naive baseline, which concatenates the question into every branch and applies per-branch cross-entropy, reaches $\rho = 0.962$ after one epoch and $0.944$ at convergence (\textbf{Appendix~E}), consistent with shared language input and identical per-class supervision driving every branch toward the same predictor. Naive exhibits the highest branch similarity and prior alignment and trails the full model by $4.3$~EM$_R$. Two component ablations isolate the primary role of each safeguard.

\noindent\textbf{Branch diversity alone does not guarantee valid attribution.}
\looseness=-1 Removing $z_{\mathrm{lang}}$ produces the most diverse branches ($\rho = 0.015$), yet fails V2 and V3: without a dedicated sink, the visual logits realign with the measured blind prior ($R^2_{\mathrm{VIS}}$: $0.155 \to 0.560$), and per-type attribution decouples from the human map (GC: $0.80 \to 0.44$), the $S$ column carrying the largest contribution for most question types (Figure~\ref{fig:qtype_ablation}c). Low $\rho$ alone is not sufficient for valid decomposition.
Removing $\mathcal{L}_{\mathrm{div}}$ shows the complementary pattern: prior alignment barely moves ($0.155 \to 0.190$) but branches re-converge ($\rho$: $0.207 \to 0.617$), defaulting to similar predictions despite different inputs (Figure~\ref{fig:qtype_ablation}b). 
The two safeguards have complementary primary effects: $z_{\mathrm{lang}}$ chiefly limits prior alignment (V2--V3), $\mathcal{L}_{\mathrm{div}}$ chiefly discourages branch convergence (V1).
The double ablation sharpens this distinction: despite retaining
$22.6$~EM$_R$, it yields the weakest joint diagnostic profile
($\rho=0.531$, $R^2_{\mathrm{VIS}}=0.579$, GC $=0.13$). Thus, similar predictive accuracy can coexist with different diagnostic profiles, and benchmark performance alone is insufficient to justify interpreting branch-specific logits.

\begin{table}[t]
\centering
\small
\setlength{\tabcolsep}{4pt}
\begin{tabular}{l c c c}
\toprule
Branch & $\Delta_{\mathrm{drop}}$ & $\Delta_{\mathrm{LOO}}$ & $p_{\mathrm{LOO}}$ \\
\midrule
$U_P$ (point-only) & $-1.8$ & $-1.2$ & $0.28$ \\
$U_I$ (image-only) & $-2.0$ & $-1.7$ & $0.13$ \\
$S$ (joint-input) & $-2.2$ & $-2.4$ & \textbf{0.03} \\
$z_{\mathrm{lang}}$ (prior) & $-8.5$ & $-0.8$ & $0.50$ \\
\bottomrule
\end{tabular}
\caption{Branch necessity on Real-3DQA. $\Delta_{\mathrm{drop}}$: branch's additive logit zeroed at inference, no retraining. $\Delta_{\mathrm{LOO}}$:
model retrained without the branch. $p_{\mathrm{LOO}}$ from exact
McNemar tests between each retrained variant and the full model.}
\label{tab:loo}
\end{table}

\subsection{Level~2: Which Visual Modality Carries the
Contribution?}\label{sec:findings}
\looseness=-1 We next use the screened readout to locate ATOM's visual contribution, probing at two levels. At the branch level, zeroing a branch's additive logit at inference measures its marginal contribution ($\Delta_{\mathrm{drop}}$), and retraining without the branch measures the unrecoverable loss ($\Delta_{\mathrm{LOO}}$). At the stream level, feature corruption damages one input modality at test time and measures corruption sensitivity, applying identically to ATOM and to baselines.

\noindent\textbf{Removing the joint-input branch costs the most.}
\looseness=-1 The two branch-level probes rank the visual branches identically (Table~\ref{tab:loo}): under retrain-LOO, removing $S$ costs the most ($-2.4$, $p_{\mathrm{LOO}} = 0.03$) and is the only removal that reaches significance, while $\Delta_{\mathrm{drop}}$ reproduces the ordering. Replacing the co-attention body of $S$ with a parameter-matched body without explicit cross-attention (concatenation followed by an MLP) lowers Real-3DQA EM$_R$ by 0.6 (24.0 vs.\ 23.4; \textbf{Appendix~H}). In a capacity-matched retrain in which the $U_P$, $U_I$, and $S$ bodies each have 28.8M parameters, zeroing $S$ still costs the most on Real-3DQA ($-4.0$ EM$_R$ vs.\ $-1.8$ for $U_I$ and $-0.6$ for $U_P$; \textbf{Appendix~H}). The loss from removing $S$ is not recovered by retraining: under input isolation, no other branch receives both modalities to rebuild the joint term; its contribution concentrates on types requiring joint evidence (navigation $+8.9$, reasoning $+10.5$; Figure~\ref{fig:qtype_ablation}a), whereas the point-only and image-only branches cover types a single stream decides and their losses fall within noise ($-1.2$ and $-1.7$, both $p_{\mathrm{LOO}} > 0.1$).
The prior branch breaks the two-probe agreement: the largest inference-time drop of all ($-8.5$) against a negligible retraining loss ($-0.8$, $p_{\mathrm{LOO}} = 0.50$). The asymmetry follows from the additive design: the visual branches are trained as evidence \emph{over} the prior, so zeroing $\mathbf{z}_{\mathrm{lang}}$ at inference removes a term no visual branch was trained to supply, whereas retraining without it lets the visual branches absorb the prior themselves---recovering accuracy at the cost of the contamination and coherence criteria (V2--V3; Table~\ref{tab:ablation}).

\noindent\textbf{Fully replacing image-stream features costs more.}
\looseness=-1 Branch-level probes apply only to ATOM, so cross-architecture comparison requires intervening on the input features. We corrupt each modality's feature tensor with the same interpolation operator, progressively replacing clean features with noise matched to their per-channel statistics while the other stream is held clean (Figure~\ref{fig:corruption}a).
At full replacement, image-stream corruption costs more than point-stream corruption for ATOM ($-3.7$ vs.\ $-2.2$), Chat-Scene ($-3.7$ vs.\ $-1.8$), and DSPNet ($-4.2$ vs.\ $+0.4$; Figure~\ref{fig:corruption}b).
The curves (Figure~\ref{fig:corruption}c) locate where the asymmetry arises: ATOM and Chat-Scene degrade monotonically under either corruption, with point- and image-stream damage comparable at partial doses and the image-stream deficit opening at full replacement, whereas DSPNet's accuracy never decreases under point-stream corruption at any dose.
For ATOM, the per-type profiles show how aggregate sensitivity understates the point stream: $U_P$'s largest contribution sits on a small category (state, $+8.2$, $n{=}73$) while its contribution to the largest (spatial relation, $n{=}386$) is modest ($+2.1$; Figure~\ref{fig:qtype_ablation}a), so category-level importance is diluted in the aggregate. Lower point-stream sensitivity reflects where this evidence is exercised, not that it is dispensable.

\section{Limitations}
\looseness=-1 First, our internal readout is validated only on a closed-vocabulary specialist architecture. The additive decomposition assumes a single classification step; extending it to autoregressive 3D-LLMs, where branch logits would need to compose across generated tokens, requires restructuring the readout and has not been demonstrated. 
Second, the audit is instantiated on one benchmark family (SQA3D); porting it to a new benchmark requires re-eliciting the question-type-to-modality map and re-screening the readout before any attribution is read. 
Third, and more minor, the branch labels are operational rather than pure modality partitions: the point stream carries RGB alongside geometry, and the image stream is sampled via 3D projection with occlusion masking.
\section{Conclusion}
\looseness=-1 Our evidence has three scopes. \emph{Dataset, independent of ATOM:} on Real-3DQA, the lexical prior correctly answers 153 questions missed by the blind classifier, even though the two achieve similar aggregate accuracy. Benchmark screening should therefore compare their question-level coverage and check flagged questions for reliance on scene evidence. \emph{Within ATOM:} additive logits expose how each branch scores each answer, and removing the joint-input branch gives the largest observed loss among visual branches, including in a capacity-matched model. These readouts are conditioned on ATOM's architecture. \emph{Across models:} in ATOM, DSPNet, and Chat-Scene, accuracy drops more when image-stream features are fully replaced than when point-stream features are fully replaced. This result describes sensitivity under one intervention, at full replacement only, on the SQA3D benchmark family. Testing whether it persists on independently constructed benchmarks remains future work.

\section{Acknowledgments}
This research is supported by the Hong Kong Polytechnic University (PolyU)'s Start-up Fund for New Recruits Under Grant (Project ID: P0046056), PolyU Department of Industrial and Systems Engineering Under Grant (Project ID: P0056354), PolyU Faculty of Engineering Under Grant (Project ID: P0064048), University of Warwick -- The Hong Kong Polytechnic University Joint Seed Fund Under Grant (Project ID: P0063938), the Research Grant Council's General Research Fund Under Grant (Project ID: P0056902), and PolyU RIAM -- Research Institute for Advanced Manufacturing Under Grant (No. P0056767, P0064368).

\bibliography{aaai2027}

\begin{thebibliography}{38}
\providecommand{\natexlab}[1]{#1}

\bibitem[{Abnar and Zuidema(2020)}]{abnar2020quantifying}
Abnar, S.; and Zuidema, W. 2020.
\newblock Quantifying attention flow in transformers.
\newblock In \emph{Proceedings of the 58th Annual Meeting of the Association
  for Computational Linguistics}, 4190--4197.

\bibitem[{Azuma et~al.(2022)Azuma, Miyanishi, Kurita, and
  Kawanabe}]{azuma2022scanqa}
Azuma, D.; Miyanishi, T.; Kurita, S.; and Kawanabe, M. 2022.
\newblock {ScanQA}: {3D} question answering for spatial scene understanding.
\newblock In \emph{Proceedings of the IEEE/CVF Conference on Computer Vision
  and Pattern Recognition}, 19129--19139.

\bibitem[{Cadene et~al.(2019)Cadene, Dancette, Cord, Parikh
  et~al.}]{cadene2019rubi}
Cadene, R.; Dancette, C.; Cord, M.; Parikh, D.; et~al. 2019.
\newblock {RUBi}: Reducing unimodal biases for visual question answering.
\newblock \emph{Advances in Neural Information Processing Systems}, 32.

\bibitem[{Clark, Yatskar, and Zettlemoyer(2019)}]{clark2019donteasywayout}
Clark, C.; Yatskar, M.; and Zettlemoyer, L. 2019.
\newblock Don't take the easy way out: Ensemble based methods for avoiding
  known dataset biases.
\newblock In \emph{Proceedings of the 2019 Conference on Empirical Methods in
  Natural Language Processing and the 9th International Joint Conference on
  Natural Language Processing}.

\bibitem[{Dai et~al.(2017)Dai, Chang, Savva, Halber, Funkhouser, and
  Nie{\ss}ner}]{dai2017scannet}
Dai, A.; Chang, A.~X.; Savva, M.; Halber, M.; Funkhouser, T.; and Nie{\ss}ner,
  M. 2017.
\newblock {ScanNet}: Richly-annotated {3D} reconstructions of indoor scenes.
\newblock In \emph{Proceedings of the IEEE Conference on Computer Vision and
  Pattern Recognition}, 5828--5839.

\bibitem[{Ding and Chen(2025)}]{ding2025rag}
Ding, S.; and Chen, Y. 2025.
\newblock {RAG-VR}: Leveraging retrieval-augmented generation for {3D} question
  answering in {VR} environments.
\newblock In \emph{2025 IEEE Conference on Virtual Reality and 3D User
  Interfaces Abstracts and Workshops (VRW)}, 131--136. IEEE.

\bibitem[{Hessel and Lee(2020)}]{hessel2020does}
Hessel, J.; and Lee, L. 2020.
\newblock Does my multimodal model learn cross-modal interactions? It’s
  harder to tell than you might think!
\newblock In \emph{Proceedings of the 2020 Conference on Empirical Methods in
  Natural Language Processing (EMNLP)}, 861--877.

\bibitem[{Hong et~al.(2023)Hong, Zhen, Chen, Zheng, Du, Chen, and
  Gan}]{hong20233d}
Hong, Y.; Zhen, H.; Chen, P.; Zheng, S.; Du, Y.; Chen, Z.; and Gan, C. 2023.
\newblock {3D-LLM}: Injecting the {3D} world into large language models.
\newblock \emph{Advances in Neural Information Processing Systems}, 36:
  20482--20494.

\bibitem[{Huang et~al.(2024{\natexlab{a}})Huang, Chen, Wang, Huang, Xu, Wang,
  Liu, Cheng, Zhao, Pang et~al.}]{huang2024chat}
Huang, H.; Chen, Y.; Wang, Z.; Huang, R.; Xu, R.; Wang, T.; Liu, L.; Cheng, X.;
  Zhao, Y.; Pang, J.; et~al. 2024{\natexlab{a}}.
\newblock {Chat-Scene}: Bridging {3D} scene and large language models with
  object identifiers.
\newblock \emph{Advances in Neural Information Processing Systems}, 37:
  113991--114017.

\bibitem[{Huang et~al.(2025)Huang, Jia, Wang, Zhu, Linghu, Li, Zhu, and
  Huang}]{huang2025unveilingmist3dvisionlanguage}
Huang, J.; Jia, B.; Wang, Y.; Zhu, Z.; Linghu, X.; Li, Q.; Zhu, S.-C.; and
  Huang, S. 2025.
\newblock Unveiling the mist over {3D} vision-language understanding:
  Object-centric evaluation with chain-of-analysis.
\newblock In \emph{Proceedings of the IEEE/CVF Conference on Computer Vision
  and Pattern Recognition}.

\bibitem[{Huang et~al.(2024{\natexlab{b}})Huang, Yong, Ma, Linghu, Li, Wang,
  Li, Zhu, Jia, and Huang}]{huang2023embodied}
Huang, J.; Yong, S.; Ma, X.; Linghu, X.; Li, P.; Wang, Y.; Li, Q.; Zhu, S.-C.;
  Jia, B.; and Huang, S. 2024{\natexlab{b}}.
\newblock An embodied generalist agent in {3D} world.
\newblock In \emph{International Conference on Machine Learning}.

\bibitem[{Liang et~al.(2023)Liang, Cheng, Fan, Ling, Nie, Chen, Deng, Allen,
  Auerbach, Mahmood et~al.}]{liang2023quantifying}
Liang, P.~P.; Cheng, Y.; Fan, X.; Ling, C.~K.; Nie, S.; Chen, R.; Deng, Z.;
  Allen, N.; Auerbach, R.; Mahmood, F.; et~al. 2023.
\newblock Quantifying \& modeling multimodal interactions: An information
  decomposition framework.
\newblock \emph{Advances in Neural Information Processing Systems}, 36:
  27351--27393.

\bibitem[{Liu et~al.(2021)Liu, Lin, Cao, Hu, Wei, Zhang, Lin, and
  Guo}]{liu2021swin}
Liu, Z.; Lin, Y.; Cao, Y.; Hu, H.; Wei, Y.; Zhang, Z.; Lin, S.; and Guo, B.
  2021.
\newblock {Swin Transformer}: Hierarchical vision transformer using shifted
  windows.
\newblock In \emph{Proceedings of the IEEE/CVF International Conference on
  Computer Vision}, 10012--10022.

\bibitem[{Lundberg and Lee(2017)}]{lundberg2017unified}
Lundberg, S.~M.; and Lee, S.-I. 2017.
\newblock A unified approach to interpreting model predictions.
\newblock \emph{Advances in Neural Information Processing Systems}, 30.

\bibitem[{Luo et~al.(2025)Luo, Liu, Chen, Li, Wang, Li, and
  Lin}]{luo2025dspnet}
Luo, J.; Liu, Y.; Chen, W.; Li, Z.; Wang, Y.; Li, G.; and Lin, L. 2025.
\newblock {DSPNet}: Dual-vision scene perception for robust {3D} question
  answering.
\newblock In \emph{Proceedings of the IEEE/CVF Conference on Computer Vision
  and Pattern Recognition}.

\bibitem[{Ma et~al.(2026)Ma, Sun, Chen, Bhalgat, Gu, Chang, Armeni, Laina,
  Peng, and Prisacariu}]{ma20263dlargelanguagemodels}
Ma, X.; Sun, T.; Chen, S.; Bhalgat, Y.; Gu, J.; Chang, A.~X.; Armeni, I.;
  Laina, I.; Peng, S.; and Prisacariu, V.~A. 2026.
\newblock Do {3D} large language models really understand {3D} spatial
  relationships?
\newblock In \emph{International Conference on Learning Representations}.

\bibitem[{Ma et~al.(2022)Ma, Yong, Zheng, Li, Liang, Zhu, and
  Huang}]{ma2022sqa3d}
Ma, X.; Yong, S.; Zheng, Z.; Li, Q.; Liang, Y.; Zhu, S.-C.; and Huang, S. 2022.
\newblock {SQA3D}: Situated question answering in {3D} scenes.
\newblock \emph{arXiv preprint arXiv:2210.07474}.

\bibitem[{Man, Gui, and Wang(2024)}]{man2024situational}
Man, Y.; Gui, L.-Y.; and Wang, Y.-X. 2024.
\newblock Situational awareness matters in {3D} vision language reasoning.
\newblock In \emph{Proceedings of the IEEE/CVF Conference on Computer Vision
  and Pattern Recognition}, 13678--13688.

\bibitem[{Marcu et~al.(2024)Marcu, Chen, H{\"u}nermann, Karnsund, Hanotte,
  Chidananda, Nair, Badrinarayanan, Kendall, Shotton et~al.}]{marcu2024lingoqa}
Marcu, A.-M.; Chen, L.; H{\"u}nermann, J.; Karnsund, A.; Hanotte, B.;
  Chidananda, P.; Nair, S.; Badrinarayanan, V.; Kendall, A.; Shotton, J.;
  et~al. 2024.
\newblock {LingoQA}: Visual question answering for autonomous driving.
\newblock In \emph{European Conference on Computer Vision}, 252--269. Springer.

\bibitem[{Mo and Liu(2024)}]{mo2024bridging}
Mo, W.; and Liu, Y. 2024.
\newblock Bridging the gap between {2D} and {3D} visual question answering: A
  fusion approach for {3D} {VQA}.
\newblock In \emph{Proceedings of the AAAI Conference on Artificial
  Intelligence}, volume~38, 4261--4268.

\bibitem[{Niu et~al.(2021)Niu, Tang, Zhang, Lu, Hua, and
  Wen}]{niu2021counterfactual}
Niu, Y.; Tang, K.; Zhang, H.; Lu, Z.; Hua, X.-S.; and Wen, J.-R. 2021.
\newblock Counterfactual {VQA}: A cause-effect look at language bias.
\newblock In \emph{Proceedings of the IEEE/CVF Conference on Computer Vision
  and Pattern Recognition}, 12700--12710.

\bibitem[{Qi et~al.(2019)Qi, Litany, He, and Guibas}]{qi2019deep}
Qi, C.~R.; Litany, O.; He, K.; and Guibas, L.~J. 2019.
\newblock Deep {Hough} voting for {3D} object detection in point clouds.
\newblock In \emph{Proceedings of the IEEE/CVF International Conference on
  Computer Vision}, 9277--9286.

\bibitem[{Qi et~al.(2017)Qi, Yi, Su, and Guibas}]{qi2017pointnet++}
Qi, C.~R.; Yi, L.; Su, H.; and Guibas, L.~J. 2017.
\newblock {PointNet++}: Deep hierarchical feature learning on point sets in a
  metric space.
\newblock \emph{Advances in Neural Information Processing Systems}, 30.

\bibitem[{Qi et~al.(2026)Qi, Zhang, Fang, Wang, and Zhao}]{qi2025gpt4scene}
Qi, Z.; Zhang, Z.; Fang, Y.; Wang, J.; and Zhao, H. 2026.
\newblock {GPT4Scene}: Understand {3D} scenes from videos with vision-language
  models.
\newblock In \emph{International Conference on Learning Representations}.

\bibitem[{Qian et~al.(2024)Qian, Chen, Zhuo, Jiao, and
  Jiang}]{qian2024nuscenes}
Qian, T.; Chen, J.; Zhuo, L.; Jiao, Y.; and Jiang, Y.-G. 2024.
\newblock {NuScenes-QA}: A multi-modal visual question answering benchmark for
  autonomous driving scenario.
\newblock In \emph{Proceedings of the AAAI Conference on Artificial
  Intelligence}, volume~38, 4542--4550.

\bibitem[{Reimers and Gurevych(2019)}]{reimers2019sentence}
Reimers, N.; and Gurevych, I. 2019.
\newblock {Sentence-BERT}: Sentence embeddings using {Siamese} {BERT}-networks.
\newblock In \emph{Proceedings of the 2019 Conference on Empirical Methods in
  Natural Language Processing and the 9th International Joint Conference on
  Natural Language Processing}.

\bibitem[{Selvaraju et~al.(2017)Selvaraju, Cogswell, Das, Vedantam, Parikh, and
  Batra}]{selvaraju2017grad}
Selvaraju, R.~R.; Cogswell, M.; Das, A.; Vedantam, R.; Parikh, D.; and Batra,
  D. 2017.
\newblock {Grad-CAM}: Visual explanations from deep networks via gradient-based
  localization.
\newblock In \emph{Proceedings of the IEEE International Conference on Computer
  Vision}, 618--626.

\bibitem[{Song et~al.(2025)Song, Blukis, Tremblay, Tyree, Su, and
  Birchfield}]{song2025robospatial}
Song, C.~H.; Blukis, V.; Tremblay, J.; Tyree, S.; Su, Y.; and Birchfield, S.
  2025.
\newblock {RoboSpatial}: Teaching spatial understanding to {2D} and {3D}
  vision-language models for robotics.
\newblock In \emph{Proceedings of the IEEE/CVF Conference on Computer Vision
  and Pattern Recognition}, 15768--15780.

\bibitem[{Wang et~al.(2025)Wang, Yu, Wu, Tang, Zhang, and Sun}]{wang20253d}
Wang, F.; Yu, S.; Wu, J.; Tang, J.; Zhang, H.; and Sun, Q. 2025.
\newblock {3D} question answering via only {2D} vision-language models.
\newblock In \emph{International Conference on Machine Learning}.

\bibitem[{Williams and Beer(2010)}]{williams2010nonnegative}
Williams, P.~L.; and Beer, R.~D. 2010.
\newblock Nonnegative decomposition of multivariate information.
\newblock \emph{arXiv preprint arXiv:1004.2515}.

\bibitem[{Wu et~al.(2025)Wu, DeTone, Frost, Shen, Xie, Yang, Engel, Newcombe,
  Zhao, and Straub}]{wu2025sonataselfsupervisedlearningreliable}
Wu, X.; DeTone, D.; Frost, D.; Shen, T.; Xie, C.; Yang, N.; Engel, J.;
  Newcombe, R.; Zhao, H.; and Straub, J. 2025.
\newblock {Sonata}: Self-supervised learning of reliable point representations.
\newblock In \emph{Proceedings of the IEEE/CVF Conference on Computer Vision
  and Pattern Recognition}.

\bibitem[{Wu et~al.(2024)Wu, Jiang, Wang, Liu, Liu, Qiao, Ouyang, He, and
  Zhao}]{wu2024point}
Wu, X.; Jiang, L.; Wang, P.-S.; Liu, Z.; Liu, X.; Qiao, Y.; Ouyang, W.; He, T.;
  and Zhao, H. 2024.
\newblock {Point Transformer V3}: Simpler, faster, stronger.
\newblock In \emph{Proceedings of the IEEE/CVF Conference on Computer Vision
  and Pattern Recognition}, 4840--4851.

\bibitem[{Yang, Wang, and Hu(2025)}]{yang2025efficient}
Yang, Z.; Wang, H.; and Hu, D. 2025.
\newblock Efficient quantification of multimodal interaction at sample level.
\newblock \emph{arXiv preprint arXiv:2506.17248}.

\bibitem[{Yu et~al.(2019)Yu, Yu, Cui, Tao, and Tian}]{yu2019deep}
Yu, Z.; Yu, J.; Cui, Y.; Tao, D.; and Tian, Q. 2019.
\newblock Deep modular co-attention networks for visual question answering.
\newblock In \emph{Proceedings of the IEEE/CVF Conference on Computer Vision
  and Pattern Recognition}, 6281--6290.

\bibitem[{Zemskova and
  Yudin(2025)}]{zemskova20253dgraphllmcombiningsemanticgraphs}
Zemskova, T.; and Yudin, D. 2025.
\newblock {3DGraphLLM}: Combining semantic graphs and large language models for
  {3D} scene understanding.
\newblock In \emph{Proceedings of the IEEE/CVF International Conference on
  Computer Vision}.

\bibitem[{Zhen et~al.(2024)Zhen, Qiu, Chen, Yang, Yan, Du, Hong, and
  Gan}]{zhen20243d}
Zhen, H.; Qiu, X.; Chen, P.; Yang, J.; Yan, X.; Du, Y.; Hong, Y.; and Gan, C.
  2024.
\newblock {3D-VLA}: A {3D} vision-language-action generative world model.
\newblock In \emph{International Conference on Machine Learning}.

\bibitem[{Zheng, Huang, and Wang(2025)}]{zheng2025video}
Zheng, D.; Huang, S.; and Wang, L. 2025.
\newblock {Video-3D LLM}: Learning position-aware video representation for {3D}
  scene understanding.
\newblock In \emph{Proceedings of the IEEE/CVF Conference on Computer Vision
  and Pattern Recognition}, 8995--9006.

\bibitem[{Zhu et~al.(2023)Zhu, Ma, Chen, Deng, Huang, and Li}]{zhu20233d}
Zhu, Z.; Ma, X.; Chen, Y.; Deng, Z.; Huang, S.; and Li, Q. 2023.
\newblock {3D-VisTA}: Pre-trained transformer for {3D} vision and text
  alignment.
\newblock In \emph{Proceedings of the IEEE/CVF International Conference on
  Computer Vision}, 2911--2921.

\end{thebibliography}

\ifextended
\clearpage
\section*{Technical Appendix}
This appendix provides supplementary material for the main text.
We organize the appendix as follows:
\textbf{Appendix~A} presents theoretical proofs;
\textbf{Appendix~B} details the validation metrics and human question-type--modality map;
\textbf{Appendix~C} provides per-question-type analysis;
\textbf{Appendix~D} provides the full 2$\times$2 ablation grid;
\textbf{Appendix~E} shows the naive collapse trajectory;
\textbf{Appendix~F} reports multi-seed replication;
\textbf{Appendix~G} tests an alternative backbone and an adversarial encoder pairing;
\textbf{Appendix~H} addresses the capacity confound with a matched-parameter control;
\textbf{Appendix~I} compares against post-hoc attribution;
\textbf{Appendix~J} details the corruption protocol and additional corruptions;
\textbf{Appendix~K} contains additional qualitative examples.

\section*{Appendix A: Theoretical Results}
\subsection*{A.1\quad Shapley Value in Additive Games}

We prove that ATOM's additive logit fusion (Eq.~(1))
yields closed-form per-branch Shapley values equal to each branch's
own logit vector.
 
\paragraph{Setup.}
A cooperative game $(N, v)$ consists of a player set
$N = \{1, \ldots, n\}$ and a characteristic function
$v : 2^N \to \mathbb{R}$ with $v(\emptyset) = 0$.
The Shapley value of player~$j$ is
\begin{equation}\label{eq:shapley}
  \phi_j(v)
  = \sum_{S \subseteq N \setminus \{j\}}
    \frac{|S|!\;(n - |S| - 1)!}{n!}
    \bigl[\,v(S \cup \{j\}) - v(S)\,\bigr].
\end{equation}
A game is \emph{additive} if $v(S) = \sum_{j \in S} c_j$
for fixed constants $c_1, \ldots, c_n$.
 
\begin{theorem}\label{thm:shapley_additive}
In an additive game $v(S) = \sum_{j \in S} c_j$, the
Shapley value of every player equals its own constant:
$\phi_j(v) = c_j$.
\end{theorem}
 
\begin{proof}
For any coalition $S \subseteq N \setminus \{j\}$, the
marginal contribution of~$j$ is
\[
  v(S \cup \{j\}) - v(S)
  = \textstyle\sum_{k \in S \cup \{j\}} c_k
    - \sum_{k \in S} c_k
  = c_j,
\]
which is independent of~$S$. Substituting into
Eq.~\eqref{eq:shapley} and factoring out $c_j$:
\[
  \phi_j(v)
  = c_j
    \sum_{S \subseteq N \setminus \{j\}}
    \frac{|S|!\;(n\!-\!|S|\!-\!1)!}{n!}.
\]
Grouping subsets by size $s = |S|$, there are
$\binom{n-1}{s}$ subsets of $N \setminus \{j\}$ of
size~$s$, so the coefficient sum becomes
\begin{align}
  &\sum_{s=0}^{n-1}
  \binom{n\!-\!1}{s}
  \frac{s!\,(n\!-\!s\!-\!1)!}{n!} \notag\\
  &= \sum_{s=0}^{n-1}
    \frac{(n\!-\!1)!}{s!\,(n\!-\!1\!-\!s)!}
    \cdot \frac{s!\,(n\!-\!s\!-\!1)!}{n!}
  = \sum_{s=0}^{n-1} \frac{1}{n}
  = 1. \notag
\end{align}
Therefore $\phi_j(v) = c_j$.
\end{proof}
 
\paragraph{Vector-valued extension.}
Each ATOM branch produces a logit vector
$\mathbf{z}_n \in \mathbb{R}^C$ over $C\!=\!706$ answer
classes. Since the additive fusion
$\mathbf{z}_f = \sum_j \mathbf{z}_j$ is independent
across classes, Theorem~\ref{thm:shapley_additive} applies
component-wise: the vector-valued Shapley value of
branch~$j$ is $\boldsymbol{\phi}_j = \mathbf{z}_j$, and
efficiency holds in vector form,
$\sum_j \boldsymbol{\phi}_j = \mathbf{z}_f$.
 
\paragraph{Application to ATOM.}
The four players are
$N = \{z_{\mathrm{lang}},\, z_{U_P},\, z_{U_I},\, z_S\}$
with game value
$v(S) = \sum_{j \in S} \mathbf{z}_j$. By the theorem,
each branch's logit vector \emph{is} its Shapley value:
the bars in Figure~1a are not post-hoc
estimates but exact terms of a cooperative-game
decomposition, computable in a single forward
pass.
This property depends entirely on additive fusion. Under
non-additive alternatives such as concatenation followed by
an MLP, the marginal contribution of each branch varies
with the coalition, requiring exhaustive evaluation over
$2^{n-1}$ subsets or sampling-based approximation.

\paragraph{Scope of the readout.}
Additivity makes each branch logit an exact term of ATOM's
prediction; it does not by itself make the allocation unique across
all parameterizations. Two mechanisms pin the split down in
practice: the auxiliary CE pulls $\mathbf{z}_{\mathrm{lang}}$ toward the text-only predictor, a signal the visual branches do not receive (Prop.~\ref{prop:asym}), and input isolation fixes what
each visual branch can compute from. Any residual freedom---a
per-class-uniform shift between branches---leaves softmax outputs
and every centered diagnostic unchanged. We accordingly interpret
the branches as architecture-conditioned pathway readouts, screened
by the validity criteria before interpretation.

\paragraph{Logit-level vs.\ probability-level readout.} The readout is exact at the logit level. Because
$\arg\max$ is preserved through the monotonic softmax,
the predicted class is determined entirely by the logit
sum $\mathbf{z}_f$: each branch's logit $z_n^{(c)}$
measures how much that branch shifts the score of class $c$
relative to other classes, and a unit increase in
$z_n^{(c)}$ has the same effect regardless of which other
branches are present. At the probability level, softmax
introduces nonlinear interactions---the probability
assigned to class $c$ depends on the logits of all other
classes---so per-branch probability shares would require approximation. We therefore report per-sample readouts at the logit level.

\subsection*{A.2\quad Gradient Separation under Stop-Gradient}

ATOM's four branches share a single text encoder $\phi_T$
parameterized by $\theta_{\mathrm{text}}$.  Two losses act
on the fused logits and the prior logits respectively:
\[
  \mathcal{L}
  = \underbrace{\mathrm{CE}(\mathbf{z}_f,\, y)}_{\text{main}}
  + \alpha\,
    \underbrace{\mathrm{CE}(\mathbf{z}_{\mathrm{lang}},\, y)}_{\text{auxiliary}}.
\]
We omit $\lambda_{\mathrm{div}}\mathcal{L}_{\mathrm{div}}$ here: it depends only on the visual logits, so it adds a term to $\nabla_{\mathbf{z}_n}\mathcal{L}$, leaves $\nabla_{\mathbf{z}_{\mathrm{lang}}}\mathcal{L}$ unchanged, and reaches $\theta_{\mathrm{text}}$ only through Path~B below; the conclusions of both propositions hold with it included. For the decomposition to be meaningful, the auxiliary term
must train only the prior classifier, not reshape the
shared encoder or the visual branches.  We state two
propositions that jointly guarantee this.
 
\begin{proposition}[Asymmetric logit-level gradient]
\label{prop:asym}
Under the total loss $\mathcal{L}$, the logit-level
gradients of the prior branch and any visual branch $n$
are:
\begin{align}
  \nabla_{\mathbf{z}_{\mathrm{lang}}} \mathcal{L}
    &= (p_f - y) + \alpha\,(p_{\mathrm{lang}} - y),
    \label{eq:grad_lang} \\
  \nabla_{\mathbf{z}_n} \mathcal{L}
    &= (p_f - y),
    \label{eq:grad_vis}
\end{align}
where $p_f = \mathrm{softmax}(\mathbf{z}_f)$ and
$p_{\mathrm{lang}} = \mathrm{softmax}(\mathbf{z}_{\mathrm{lang}})$.
\end{proposition}
 
\begin{proof}
By the chain rule,
$\partial\mathcal{L}/\partial z_{f,c} = p_{f,c} - y_c$.
Because $\mathbf{z}_f = \mathbf{z}_{\mathrm{lang}}
+ \sum_n \mathbf{z}_n$, we have
$\partial z_{f,c} / \partial z_{\mathrm{lang},c} = 1$ and
$\partial z_{f,c} / \partial z_{n,c} = 1$.
The auxiliary term
$\mathrm{CE}(\mathbf{z}_{\mathrm{lang}}, y)$ depends
only on $\mathbf{z}_{\mathrm{lang}}$, contributing
$\alpha(p_{\mathrm{lang},c} - y_c)$ to
$\nabla_{\mathbf{z}_{\mathrm{lang}}}$ and zero to
$\nabla_{\mathbf{z}_n}$.
Summing gives Eqs.~\eqref{eq:grad_lang}--\eqref{eq:grad_vis}.
\end{proof}
 
\noindent
\textbf{Consequence.}
The auxiliary term $\alpha(p_{\mathrm{lang}} - y)$ pulls $\mathbf{z}_{\mathrm{lang}}$ toward the question-only predictor, while the visual branches receive no auxiliary
signal.  Without this asymmetry, the main CE alone sends
the identical gradient $(p_f - y)$ to every branch, providing no specialization
force.
 
\begin{proposition}[Stop-gradient isolates the shared encoder]
\label{prop:sg}
In ATOM, both $\mathbf{q}_{\mathrm{global}}$ (input to the
prior classifier) and $\mathbf{Q}$ (QGV query tokens) are
derived from the shared text encoder $\phi_T$.
Without $\mathrm{sg}(\mathbf{q}_{\mathrm{global}})$, the
gradient of $\mathcal{L}$ with respect to
$\theta_{\mathrm{text}}$ flows through three paths:
\begin{align}
  \frac{\partial \mathcal{L}}
       {\partial \theta_{\mathrm{text}}}
  &= \underbrace{
       (p_f - y)^\top
       \frac{\partial \mathbf{z}_{\mathrm{lang}}}
            {\partial \mathbf{q}_{\mathrm{global}}}
       \frac{\partial \mathbf{q}_{\mathrm{global}}}
            {\partial \theta_{\mathrm{text}}}
     }_{\text{Path A: main loss via } z_{\mathrm{lang}}}
  \notag\\
  &\quad+ \underbrace{
       \sum_n
       (p_f - y)^\top
       \frac{\partial \mathbf{z}_n}
            {\partial \mathbf{Q}}
       \frac{\partial \mathbf{Q}}
            {\partial \theta_{\mathrm{text}}}
     }_{\text{Path B: main loss via QGV}}
  \notag\\
  &\quad+ \underbrace{
       \alpha\,(p_{\mathrm{lang}} - y)^\top
       \frac{\partial \mathbf{z}_{\mathrm{lang}}}
            {\partial \mathbf{q}_{\mathrm{global}}}
       \frac{\partial \mathbf{q}_{\mathrm{global}}}
            {\partial \theta_{\mathrm{text}}}
     }_{\text{Path C: auxiliary loss via } z_{\mathrm{lang}}}.
  \label{eq:three_paths}
\end{align}
Paths A and C push $\theta_{\mathrm{text}}$ toward
embeddings that are maximally predictive of the answer from
language alone; Path B pushes $\theta_{\mathrm{text}}$
toward embeddings that serve as effective QGV query tokens
for visual retrieval.
Applying $\mathrm{sg}(\mathbf{q}_{\mathrm{global}})$
severs the
$\mathbf{q}_{\mathrm{global}} \to \theta_{\mathrm{text}}$
edge in the computation graph, eliminating Paths A and C:
\begin{equation}\label{eq:sg_result}
  \frac{\partial \mathcal{L}}
       {\partial \theta_{\mathrm{text}}}
  = \sum_n
    (p_f - y)^\top
    \frac{\partial \mathbf{z}_n}
         {\partial \mathbf{Q}}
    \frac{\partial \mathbf{Q}}
         {\partial \theta_{\mathrm{text}}}
  \qquad \text{(Path B only)}.
\end{equation}
\end{proposition}
 
\begin{proof}
The stop-gradient operator treats its input as a constant
during backpropagation.  In the computation graph,
$\mathbf{q}_{\mathrm{global}}$ feeds into the prior
classifier via $\mathrm{sg}(\mathbf{q}_{\mathrm{global}})$.
Because
$\partial\,\mathrm{sg}(\mathbf{q}_{\mathrm{global}})
/ \partial\,\theta_{\mathrm{text}} = \mathbf{0}$
by definition, every gradient path that passes through
$\mathbf{q}_{\mathrm{global}}$ is blocked.  Paths A and C
both traverse this edge; Path B routes through $\mathbf{Q}$
(the token-level features, not the mean pool) and is
unaffected.  The prior classifier
$W_1^{(\mathrm{lang})}, W_2^{(\mathrm{lang})}$ still
receives gradient from both losses (via
$\partial \mathbf{z}_{\mathrm{lang}} /
\partial W^{(\mathrm{lang})}$, which does not pass through
$\theta_{\mathrm{text}}$), so it retains its ability to
learn the prior.
\end{proof}
 
\paragraph{Summary.}
Three mechanisms jointly confine the language prior to
$\mathbf{z}_{\mathrm{lang}}$:
 
\begin{table}[h]
\centering\small
\setlength{\tabcolsep}{3pt}
\begin{tabular}{p{0.40\columnwidth} c p{0.4\columnwidth}}
\toprule
Mechanism & Prop. & Prevents \\
\midrule
Aux.\ CE on $z_{\mathrm{lang}}$ only
  & \ref{prop:asym}
  & No specialization force \\
$\mathrm{sg}(q_{\mathrm{global}})$
  & \ref{prop:sg}
  & Aux.\ loss reshaping $\phi_T$ \\
QGV, no lang residual
  & (arch.)
  & Prior via side-channel \\
\bottomrule
\end{tabular}
\end{table}
 
\noindent
No single mechanism is sufficient.  Without the auxiliary
loss, the main CE sends the same gradient to every branch,
providing no specialization force.  Without stop-gradient,
the auxiliary loss reshapes the shared encoder toward
prior-predictive embeddings, degrading QGV query quality.
Without the QGV design (which passes only visual value
tokens to classifiers), a language residual connection
would let visual branches learn the prior despite receiving
no auxiliary signal.

\section*{Appendix B: Validation Metrics and Human Map}

\subsection*{B.1\quad Metric Definitions}

\textbf{Branch similarity ($\rho$).}
Given $K = 3$ visual branches with softmax-normalized outputs
$\mathbf{s}_n = \operatorname{softmax}(\mathbf{z}_n)$, we compute
the mean pairwise cosine similarity:
\[
\rho = \frac{1}{K(K-1)} \sum_{i \neq j}
\frac{\mathbf{s}_i^\top \mathbf{s}_j}
     {\|\mathbf{s}_i\| \, \|\mathbf{s}_j\|}.
\]
Low $\rho$ indicates branches produce distinct predictions; $\rho \to 1$
indicates collapse (all branches predict the same distribution).

\textbf{Prior contamination ($R^2_{\mathrm{VIS}}$).}
We class-center all visual branch logits:
$\bar{\mathbf{z}}_n^{(i)} = \mathbf{z}_n^{(i)} - \mu_n$, where
$\mu_n = \frac{1}{N} \sum_i \mathbf{z}_n^{(i)}$.
For each sample $i$, let
$\hat{\mathbf{d}}_{\mathrm{blind}}^{(i)}$ denote the unit-norm,
class-centered logit vector the trained blind baseline produces for
the \emph{same} question. $R^2_{\mathrm{VIS}}$ is the fraction of
visual-logit variance explained by these per-sample blind directions:
\[
R^2_{\mathrm{VIS}} =
\frac{\sum_n \sum_i \bigl(\bar{\mathbf{z}}_n^{(i)\top}
\hat{\mathbf{d}}_{\mathrm{blind}}^{(i)}\bigr)^2}
     {\sum_n \sum_i \|\bar{\mathbf{z}}_n^{(i)}\|^2}.
\]
Because the projection direction is question-conditional, the metric
detects contamination by the full prior $p(y \mid q)$, not merely by
a global answer-frequency axis.

\textbf{Grounding coherence (GC).}
For each question type $t$, define the empirically dominant branch as
$b^*(t) = \arg\max_{n} \Delta\mathrm{EM}_R(t, n)$, where
$\Delta\mathrm{EM}_R(t, n)$ is the drop in EM$_R$ on type-$t$
questions when branch $n$ is zeroed. Let $h(t)$ denote the
human-elicited expected branch for type $t$. Then:
\[
\mathrm{GC} = \frac{\sum_t N_t \, \mathbf{1}[b^*(t) = h(t)]}
                    {\sum_t N_t},
\]
where $N_t$ is the number of questions of type $t$. GC is
question-weighted: types with more questions contribute more.

\subsection*{B.2\quad Human Question-Type-to-Modality Map}

\paragraph{Participants.}
Five graduate students in computer vision (not involved in this
project) took part in the study.  Prior to the session, each
participant received an information sheet detailing the study's
purpose and instructions, then completed a consent form and a
demographic questionnaire.

\paragraph{Training phase.}
We first described what each input provides: the point cloud alone
($U_P$), the posed images alone ($U_I$), or both inputs processed
together ($S$), illustrated with example 3D point clouds and multi-view
images from SQA3D scenes. We described these input limitations only;
we did not indicate which question types or answers should depend on
which input. Participants then completed six warm-up questions,
distinct from the 40 study questions, to familiarize themselves with the
task format.  For each warm-up question, participants were presented
with: (1)~the situated question and context, (2)~the ground-truth
answer, (3)~a manipulable 3D point cloud visualization, and
(4)~uniformly sampled multi-view images as used during model
inference.

\paragraph{Main study.}
The study comprised 40 questions drawn
from the Real-3DQA test split, presented in alternating order across scenes.
For each question, participants were asked which visual modality a
correct answer would most likely depend on: the point cloud alone ($U_P$), the posed images alone ($U_I$), or both jointly ($S$).
Participants were required to justify their selection to prevent
arbitrary choices.  A five-minute break was provided per
10 questions.

\paragraph{Aggregation.}
We aggregated individual responses by question type. For each of the
nine Real-3DQA question types, the majority-voted modality across the
five participants was taken as the expected branch $h(t)$. The
resulting map is shown in Table~\ref{tab:human_map}.

\paragraph{Inter-annotator agreement.}
Cohen's $\kappa$ between each participant's assignments and the
majority-voted map yields substantial-to-almost-perfect agreement
($\mu = 0.76$, $\sigma = 0.12$), with three of five participants
achieving $\kappa > 0.80$. These values indicate that the expected-modality assignments reflect shared intuition about
which modality each question type depends on, not idiosyncratic
individual judgments.

\begin{table}[H]
\centering
\small
\begin{tabular}{l c c l}
\toprule
Question type & $N_t$ & $h(t)$ & Rationale (majority) \\
\midrule
spatial relation & 386 & $U_P$ & Requires 3D positions \\
number           & 297 & $S$   & Count needs shape + location \\
navigation       & 247 & $S$   & Path planning = geometry + scene \\
object           & 179 & $S$   & Identity = shape + texture \\
color            & 138 & $U_I$ & Pure appearance attribute \\
visibility       &  76 & $U_I$ & Line-of-sight from viewpoint \\
state            &  73 & $U_P$ & Physical state (open/closed) \\
shape            &  57 & $U_I$ & Pure appearance attribute \\
reasoning        &  22 & $S$   & Multi-step, needs joint evidence \\
\bottomrule
\end{tabular}
\caption{Human-elicited expected-modality map used for GC computation.}
\label{tab:human_map}
\end{table}

\section*{Appendix C: Per-Question-Type Analysis}

\subsection*{C.1\quad Prior Structure by Question Type}
 
Figure~\ref{fig:radar_prior} breaks the Level-1 baselines down by question type on Real-3DQA (EM$_R$): the marginal $P(y)$, the lexical prior $P(y \mid q_{\mathrm{lead}})$, the blind model $P(y \mid q)$, and ATOM. The lexical prior and the blind model reach similar aggregate scores (14.2 vs.\ 15.7) through different question types. The lexical prior is strongest where an interrogative phrase has a dominant answer: visibility (43.4 vs.\ 14.5 for the blind model) and navigation (36.4 vs.\ 26.7). The blind model is stronger on state (24.7 vs.\ 9.6), spatial relation (13.7 vs.\ 4.7), and object (7.8 vs.\ 0.6). ATOM exceeds both baselines on seven of the nine types; on visibility and navigation, where the lexical prior is strongest, it stays below that prior (21.1 and 35.2).
 
\begin{figure}[h]
\centering
\includegraphics[width=0.95\columnwidth]{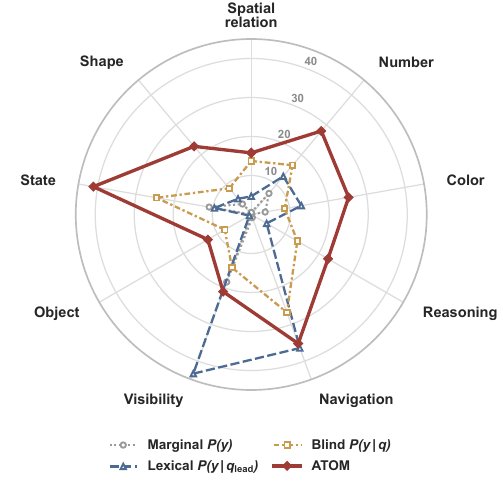}
\caption{Per-question-type EM$_R$ of the text-only baselines and ATOM on Real-3DQA. The lexical prior and the blind model reach similar aggregate scores through different question types.}
\label{fig:radar_prior}
\end{figure}
 
\subsection*{C.2\quad Cross-Model Comparison by Question Type}
 
Figure~\ref{fig:radar} compares ATOM with six published models on the nine Real-3DQA question types (EM$_R$). All models use visual input and are evaluated on the debiased test split.
 
Overall, ATOM is second only to GPT4Scene (Table~\ref{tab:main}). Per type, it scores highest among the models other than GPT4Scene on six of the nine types (number, reasoning, navigation, visibility, state, and shape, where it ties DSPNet), and on navigation it also exceeds GPT4Scene (35.2 vs.\ 29.6). It trails Chat-Scene and LEO on spatial relation, color, and object, the last by the widest margin (12.8 vs.\ 33.0 for Chat-Scene). ATOM matches or exceeds DSPNet on every type, so its 5.2-point aggregate EM$_R$ gain over DSPNet is not driven by a single question type.
 
\begin{figure}[h]
\centering
\includegraphics[width=0.95\columnwidth]{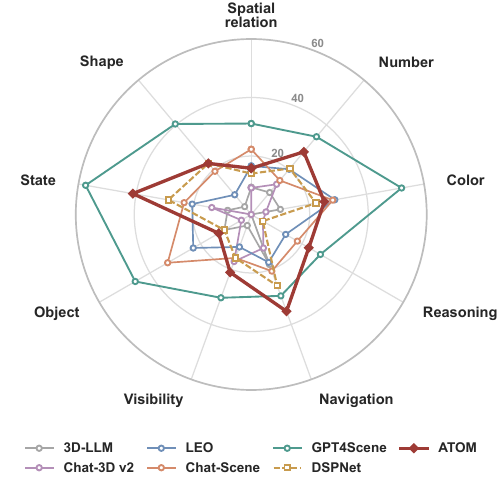}
\caption{Per-question-type EM$_R$ on Real-3DQA for ATOM and six published models.}
\label{fig:radar}
\end{figure}

\section*{Appendix D: Full 2$\times$2 Ablation Grid}

Table~\ref{tab:grid} reports the complete factorial ablation of the
two architectural safeguards ($z_{\mathrm{lang}}$ and
$\mathcal{L}_{\mathrm{div}}$). All four cells appear in Table~2; this section analyzes the two main effects and
their interaction.

\begin{table}[H]
\centering
\small
\begin{tabular}{cc ccccc}
\toprule
$z_{\mathrm{lang}}$ & $\mathcal{L}_{\mathrm{div}}$
  & EM$_R$ & VRS & $\rho \downarrow$ & $R^2_{\mathrm{VIS}} \downarrow$ & GC$\uparrow$ \\
\midrule
\checkmark & \checkmark & \textbf{24.0} & \textbf{9.5} & \textbf{0.207} & \textbf{0.155} & \textbf{0.80} \\
\checkmark & $\times$   & 22.7 & 9.5 & 0.617 & 0.190 & 0.66 \\
$\times$   & \checkmark & 23.2 & 8.2 & 0.015 & 0.560 & 0.44 \\
$\times$   & $\times$   & 22.6 & 8.7 & 0.531 & 0.579 & 0.13 \\
\bottomrule
\end{tabular}
\caption{Full $2 \times 2$ ablation grid on Real-3DQA.}
\label{tab:grid}
\end{table}

\noindent
The grid reveals two distinct main effects and an interaction.
 
\paragraph{Effect of $z_{\mathrm{lang}}$ (rows 1 vs.\ 3 and 2 vs.\ 4).}
Adding the prior branch consistently reduces prior contamination
($R^2_{\mathrm{VIS}}$: $0.560 \to 0.155$ with div; $0.579 \to 0.190$
without) and restores semantic coherence (GC: $0.44 \to 0.80$;
$0.13 \to 0.66$). Branch similarity $\rho$ rises in both cases (from 0.015 to 0.207 and from 0.531 to 0.617): once the prior
is externalized, the visual branches no longer need to carry shared
prior signal, leaving a moderately correlated visual residual. The
prior branch's role is clear: it guards V2 and V3 but is not designed
to separate branches (V1).
 
\paragraph{Effect of $\mathcal{L}_{\mathrm{div}}$ (rows 1 vs.\ 2 and 3
vs.\ 4).}
Adding the divergence loss consistently reduces branch similarity
($\rho$: $0.617 \to 0.207$ with $z_{\mathrm{lang}}$;
$0.531 \to 0.015$ without) and improves coherence (GC: $0.66 \to 0.80$;
$0.13 \to 0.44$). Prior contamination barely moves in either case
($R^2_{\mathrm{VIS}}$: $0.190 \to 0.155$; $0.579 \to 0.560$): the
divergence loss separates branches but cannot determine \emph{what}
they encode. Its role is V1 (and partially V3), not V2.
 
\paragraph{Interaction.}
Neither safeguard alone achieves full validity. Without both, the
model reaches 22.6 EM$_R$---94\% of the full model's score---yet fails
every criterion: partially collapsed ($\rho = 0.531$), heavily
prior-contaminated ($R^2_{\mathrm{VIS}} = 0.579$), and the least
coherent of all four cells (GC $= 0.13$, below even the naive
baseline's 0.46).
 
\paragraph{Accuracy--validity dissociation.}
The four variants span a narrow accuracy range (22.6--24.0 EM$_R$) but
a wide validity range ($\rho$: 0.015--0.617; GC: 0.13--0.80). The
double-ablated variant demonstrates the extreme case: a model can come within 1.4~EM$_R$ of the full model while its branch decomposition fails every criterion. No accuracy column can certify a
decomposition; only the validity criteria can.

\section*{Appendix E: Naive Collapse Trajectory}

Figure~\ref{fig:rho_trajectory} tracks branch similarity $\rho$
across all 12 training epochs for three model variants, computed on the SQA3D test set.
 
The naive baseline (shared input, per-branch CE) starts at
$\rho = 0.96$ at epoch~1 and never recovers, converging at $0.94$.
Shared language input and identical per-class supervision drive every
branch toward the same label-determined attractor from step one:
the collapse follows from the design, not from training length.
 
ATOM without $\mathcal{L}_{\mathrm{div}}$ starts at the same
$\rho \approx 0.79$ as the full model but plateaus at $0.62$ by epoch~6. Input isolation alone prevents full collapse, but without
decorrelation pressure the branches settle into partially overlapping
predictions.
 
ATOM (full) follows the same initial trajectory but keeps separating through epoch~12. The divergence loss is therefore not needed at initialization---input isolation does the early work---but drives $\rho$ down in the second half of training. The curves come from separate trajectory runs evaluated on SQA3D test; the values of the reported checkpoints are in Table~2 and Appendix~F.
 
\begin{figure}[h]
\centering
\includegraphics[width=0.9\columnwidth]{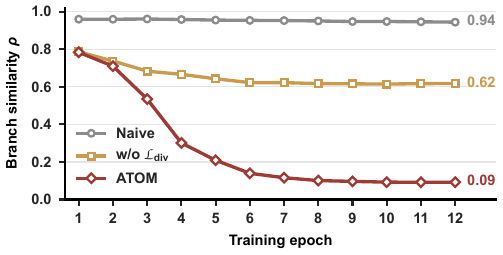}
\caption{Per-epoch branch similarity $\rho$ on SQA3D test for the naive baseline, ATOM without $\mathcal{L}_{\mathrm{div}}$, and ATOM.}
\label{fig:rho_trajectory}
\end{figure}

\section*{Appendix F: Multi-Seed Replication}

To assess sensitivity to random initialization, we retrain the full
model (ATOM) with three seeds and report mean $\pm$ standard
deviation ($\mu \pm \sigma$) on Real-3DQA.
 
\begin{table}[h]
\centering
\small
\setlength{\tabcolsep}{3.5pt}
\begin{tabular}{l cccc}
\toprule
Seed & EM$_R$ & VRS & $\rho$ & $R^2_{\mathrm{VIS}}$ \\
\midrule
A$^\star$ & 24.0 & 9.5 & 0.207 & 0.155 \\
B         & 22.8 & 9.6 & 0.012 & 0.163 \\
C           & 22.7 & 9.5 & 0.089 & 0.167 \\
\midrule
$\mu \pm \sigma$ & 23.2\,{$\pm$0.7} & 9.5\,{$\pm$0.1} & 0.10\,{$\pm$0.10} & 0.16\,{$\pm$0.01} \\
\bottomrule
\end{tabular}
\caption{Multi-seed replication of the full model on Real-3DQA.
$^\star$Seed reported in the main text.}
\end{table}
 
\noindent
$R^2_{\mathrm{VIS}}$ and VRS are stable across the three seeds
(coefficient of variation $<5\%$). $\rho$ varies more
(0.012--0.207) but stays well below the w/o $\mathcal{L}_{\mathrm{div}}$ value (0.617) for every seed. EM$_R$ varies by
$\pm$0.7 points.
 
We also replicate the leave-one-out analysis across all three seeds,
reporting the paired delta (LOO variant minus full model, same seed):

\begin{table}[h]
\centering
\small
\setlength{\tabcolsep}{4pt}
\begin{tabular}{l ccc c c}
\toprule
Removed & A$^\star$ & B & C & $\mu \pm \sigma$ & Sign \\
\midrule
w/o $U_P$ & $-1.2$ & $-0.3$ & $-1.2$ & $-0.9$\,{$\pm$0.5} & 3/3 \\
w/o $U_I$ & $-1.7$ & $-0.4$ & $-0.9$ & $-1.0$\,{$\pm$0.6} & 3/3 \\
w/o $S$   & $-2.4$ & $-1.2$ & $-2.4$ & $-2.0$\,{$\pm$0.7} & 3/3 \\
\bottomrule
\end{tabular}
\caption{Multi-seed leave-one-out on Real-3DQA
($\Delta$EM$_R$ vs.\ same-seed full model). ``Sign'' = seeds
with negative delta. Means, standard deviations, and $\Delta$ are computed from unrounded scores.}
\end{table}

\noindent
Removing the joint-input branch produces the largest drop in
\emph{every individual seed}, not only on the mean, so $S$ remains the largest drop in each seed, as in Table~3. The point-only and image-only branches cannot be separated by LOO (seed means $-0.9$ and $-1.0$).
 
On the prior-saturated SQA3D test set, the three LOO variants cannot be told apart (seed means 49.1--49.2~EM; Table~\ref{tab:sqa_loo}): a benchmark
dominated by the language prior cannot resolve visual modality
necessity. The discrimination emerges only under debiased evaluation,
corroborating the Level-1 analysis.
 
\begin{table}[h]
\centering
\small
\setlength{\tabcolsep}{4pt}
\begin{tabular}{l ccc c}
\toprule
Removed & A & B & C & $\mu \pm \sigma$ \\
\midrule
w/o $U_P$ & 49.6 & 49.1 & 48.8 & 49.1\,{$\pm$0.4} \\
w/o $U_I$ & 48.9 & 50.8 & 47.9 & 49.2\,{$\pm$1.5} \\
w/o $S$   & 48.4 & 49.4 & 49.5 & 49.1\,{$\pm$0.6} \\
\bottomrule
\end{tabular}
\caption{Multi-seed leave-one-out on SQA3D (EM@1; full model: 50.8). The three LOO variants have nearly identical seed means. Means and standard deviations are computed from unrounded scores.}
\label{tab:sqa_loo}
\end{table}

\section*{Appendix G: Alternative Encoders}
\subsection*{G.1\quad Sonata Replacement}
To test whether our findings depend on the PointNet++ backbone, we
replace it with Sonata~\citep{wu2025sonataselfsupervisedlearningreliable}, a self-supervised pretrained Point Transformer V3~\citep{wu2024point}, and retrain under the same configuration (Table~\ref{tab:backbone}).

\begin{table}[H]
\centering
\small
\begin{tabular}{l c c c c}
\toprule
Backbone & EM$_R$ & VRS & $\rho$ & $R^2_{\mathrm{VIS}}$ \\
\midrule
PointNet++ (main text) & \textbf{24.0} & \textbf{9.5} & 0.207 & 0.155 \\
Sonata                  & 21.2 & 8.7 & \textbf{0.069} & \textbf{0.151} \\
\bottomrule
\end{tabular}
\caption{Alternative point backbone. With Sonata, the branches stay separated (low $\rho$) and prior alignment stays low (low $R^2_{\mathrm{VIS}}$).}
\label{tab:backbone}
\end{table}
\subsection*{G.2\quad Adversarial Encoder Pairing}
The main model pairs a large pretrained image encoder (frozen Swin-B) with PointNet++. To test whether the ordering in Figure~\ref{fig:corruption}b follows from this pairing, we reverse it: ATOM with the Sonata point encoder and a frozen ResNet-18 image encoder, probed with the feature-space protocol of Appendix~J at full replacement (Table~\ref{tab:adversarial}). Replacing the image-stream features still costs 3.4~EM$_R$, whereas replacing the point-stream features \emph{raises} the score by $+3.2$, so the ordering holds with the encoders reversed. The gain indicates that this model's predictions do not rely positively on its point-stream features. A likely reason is that these features vary in ways the model has not learned to use, so replacing them with noise of matched statistics removes a distractor; we did not test this explanation further. Retraining the pairing without $z_{\mathrm{lang}}$ gives the same pattern ($+5.5$ for point-stream and $-1.3$ for image-stream replacement).

\begin{table}[H]
\centering
\small
\setlength{\tabcolsep}{4pt}
\begin{tabular}{l cc cc}
\toprule
& \multicolumn{2}{c}{with $z_{\mathrm{lang}}$}
& \multicolumn{2}{c}{without $z_{\mathrm{lang}}$} \\
Condition & EM$_R$ & $\Delta$ & EM$_R$ & $\Delta$ \\
\midrule
Clean          & 19.9 & ---    & 20.3 & --- \\
Point stream replaced & 23.1 & $+3.2$ & 25.9 & $+5.5$ \\
Image stream replaced & 16.6 & $-3.4$ & 19.1 & $-1.3$ \\
\bottomrule
\end{tabular}
\caption{Adversarial encoder pairing (frozen ResNet-18 image encoder, Sonata point encoder) under full feature replacement on Real-3DQA. Replacing the point-stream features with noise helps; replacing the image-stream features hurts. $\Delta$ is computed from unrounded scores.}
\label{tab:adversarial}
\end{table}

\section*{Appendix H: Capacity Confound Control}

The joint-input branch body uses co-attention layers (28.8M parameters)
while the point-only and image-only branch bodies each use a 2-block ResMLP (4.7M
parameters). To test whether the joint-input branch's importance in the
leave-one-out analysis reflects body capacity rather than its
cross-attention structure, we replace the co-attention body with a
concatenate-and-ResMLP design matched in parameter count (28.7M) and
retrain the full model.
 
The point-only and image-only branch body of the main model is a stack of $B$
pre-norm residual MLP blocks: with branch input
$\mathbf{h}^{(0)} = \mathbf{X}_n \in \mathbb{R}^{N_p \times D}$,
each block computes
\begin{equation}\label{eq:resmlp}
\begin{aligned}
  \mathbf{u}^{(l)}
    &= W_1^{(l)}\,\operatorname{LN}\!\left(\mathbf{h}^{(l-1)}\right), \\
  \mathbf{h}^{(l)}
    &= \mathbf{h}^{(l-1)}
     + W_2^{(l)}\,\operatorname{GELU}\!\left(\mathbf{u}^{(l)}\right),
  \quad l=1,\ldots,B,
\end{aligned}
\end{equation}
with $W_1^{(l)}\!\in\!\mathbb{R}^{2D\times D}$, $W_2^{(l)}\!\in\!\mathbb{R}^{D\times 2D}$, and branch output
$\mathbf{H}_n = \mathbf{h}^{(B)}$ ($B\!=\!2$; dropout omitted).

The capacity-matched replacement body concatenates the two modalities
and applies $B_S$ blocks identical in form but operating on the
concatenated input:
\begin{equation}\label{eq:synmlp}
\begin{aligned}
  \mathbf{h}^{(0)} &= [\mathbf{F}^{3D};\,\mathbf{F}^{2D}]
    \;\in\mathbb{R}^{N_p \times 2D}, \\
  \mathbf{u}^{(l)}
    &= W_1^{(l)}\,\operatorname{LN}\!\bigl(\mathbf{h}^{(l-1)}\bigr), \\
  \mathbf{h}^{(l)}
    &= \mathbf{h}^{(l-1)}
     + W_2^{(l)}\,\operatorname{GELU}\!\bigl(\mathbf{u}^{(l)}\bigr),
  \quad l=1,\ldots,B_S,
\end{aligned}
\end{equation}
where $W_1^{(l)}\!\in\!\mathbb{R}^{E\times 2D}$, $W_2^{(l)}\!\in\!\mathbb{R}^{2D\times E}$, and the hidden
dimension $E$ and depth $B_S$ are chosen so that the total body
parameter count matches the co-attention variant
(${\sim}$28.8M). A linear projection
$W_{\mathrm{proj}}\!\in\!\mathbb{R}^{D\times 2D}$ maps the
output back to $D$ dimensions before QGV.
This design gives the joint-input branch access to both modalities
through concatenation but \emph{cannot} model their interaction
through cross-attention; at matched parameter count, a performance gap cannot be explained by parameter count alone.

\begin{table}[h]
\centering
\small
\setlength{\tabcolsep}{4pt}
\begin{tabular}{l c c c c}
\toprule
$S$ body & Params & SQA3D EM & EM & EM$_R$ \\
\midrule
Co-attention & 28.8M & 50.8 & 23.3 & 24.0 \\
Concat + ResMLP & 28.7M & 49.9 & 22.3 & 23.4 \\
\bottomrule
\end{tabular}
\caption{Capacity control on SQA3D (EM) and Real-3DQA (EM, EM$_R$).
Both variants are trained under identical settings; only the $S$
body differs.}
\end{table}

\noindent
At matched capacity, the body without explicit cross-attention scores
0.6 EM$_R$ lower (24.0 vs.\ 23.4): parameter count alone does not
reproduce the co-attention body's accuracy. This control compares two
implementations of $S$ and does not test the branch ordering of the
variant. For the original model, the inference-time probe, which
removes no parameters, preserves the ordering, and $S$ is the largest
drop in every seed of the multi-seed replication.
 
\noindent\textbf{Matching all three visual branches.} The control above compares two
implementations of $S$ but leaves the $S$ body larger than the $U_P$ and $U_I$ bodies
(28.8M vs.\ 4.7M). We therefore enlarge the $U_P$ and $U_I$ bodies so that all three
visual branch bodies have 28.81M parameters and retrain ATOM under the same protocol.
Zeroing each branch at inference reduces Real-3DQA EM$_R$ by 3.97 ($S$), 1.82 ($U_I$)
and 0.61 ($U_P$), and SQA3D EM$_R$ by 0.82, 0.57 and 0.06. $S$ remains the costliest
removal on both test sets.

Per-branch parameter breakdown (full model, $D = 768$):
\begin{table}[h]
\centering
\small
\begin{tabular}{l r}
\toprule
Component & Parameters \\
\midrule
Shared encoders (PointNet++ + Swin-B + SBERT) & 207.3M \\
$U_P$ (body 4.7M + QGV 5.6M + classifier 1.1M) & 11.5M \\
$U_I$ (body 4.7M + QGV 5.6M + classifier 1.1M) & 11.5M \\
$S$ (body 28.8M + QGV 5.6M + classifier 1.1M) & 35.6M \\
$z_{\mathrm{lang}}$ classifier & 1.1M \\
\midrule
Total & 267.0M \\
\bottomrule
\end{tabular}
\caption{Per-component parameter counts.}
\end{table}

\section*{Appendix I: Comparison with Post-Hoc Attribution}
We apply grouped SHAP over three input groups (point cloud, posed
views, question text) to both DSPNet and ATOM, and compare against
the architecture-level decomposition.

\begin{table}[H]
\centering
\small
\begin{tabular}{l c c}
\toprule
Attribution share & DSPNet & ATOM \\
\midrule
Point cloud & 2.6\%  & 10.3\% \\
Posed views & 97.1\% & 89.6\% \\
Language          & 0.2\%  & 0.2\% \\
\bottomrule
\end{tabular}
\caption{Grouped SHAP attribution shares. Per-sample point-cloud and posed-view shares are nearly uncorrelated (Pearson 0.04 for DSPNet, 0.03 for
ATOM).}
\label{tab:shap}
\end{table}

\noindent
\textbf{Input attribution cannot see the prior.}
SHAP assigns language 0.2\% in both models. For ATOM, the exact readout gives a different picture: the prior branch gives the largest centered winning-class score, and the lexical prior alone reaches 14.2~EM$_R$, 59\% of ATOM's 24.0. An input-level share does not expose the prior term; the additive readout states it explicitly through a dedicated branch.

\noindent
\textbf{Where SHAP can see, it agrees.}
On the visual split, SHAP corroborates the corruption probes:
DSPNet's point-cloud share (2.6\%) matches its null point-stream corruption sensitivity, and ATOM's point-cloud share is $4\times$ larger, consistent with input isolation keeping the point stream's contribution measurable. Post-hoc attribution thus ranks input sensitivities in line with the corruption probes, but it does not separate evidence from prior, which is the split this audit requires.

\section*{Appendix J: Extended Corruption Analysis}

The main text compares image-stream and point-stream dependence at full replacement using symmetric feature-space corruption. This section specifies the protocol, tabulates the dose results, and reports additional input-space corruptions.

\paragraph{Disentangled feature-space corruption.}
The image-stream per-point features are obtained by projecting 3D seed points
into the posed views, and a visibility mask gates them by depth
consistency. Corrupting the raw cloud therefore contaminates the image stream twice over: projected coordinates shift, and the mask
collapses, zeroing the sampled features. We instead corrupt after
the projection: the full forward runs on clean geometry up to and
including image-feature sampling, then either stream's feature tensor is mixed
toward noise, $\mathbf{F} \leftarrow (1{-}\alpha)\,\mathbf{F} +
\alpha\,\boldsymbol{\epsilon}$, with $\boldsymbol{\epsilon}$
Gaussian and matched to the per-channel statistics of that stream's
clean features; $\alpha = 1$ is full replacement, and the two replacements are the same operation at the same pipeline stage. We
verify that the untouched stream's features (and, for point-stream corruption, the visibility mask) are bit-identical to the clean run
under every condition, and that the clean forward through the
corruption code path reproduces each model's clean score from its standard evaluation path exactly. For Chat-Scene, whose per-object image and point features are
cached and extracted independently, the same mixing is applied to
the corresponding feature file with the other file byte-identical
across conditions. Replacing the posed views themselves with noise images, instead of their features, produces out-of-distribution encoder features and larger damage for ATOM ($-7.0$); we report the feature-space numbers throughout.

\begin{table}[h]
\centering
\small
\setlength{\tabcolsep}{4pt}
\begin{tabular}{ll rrr}
\toprule
Family & Condition & ATOM & DSPNet & Chat-Scene \\
\midrule
\multicolumn{2}{l}{\textit{Full replacement ($\alpha=1$)}} & & & \\
& Point stream replaced & $-2.2$ & $+0.4$ & $-1.8$ \\
& Image stream replaced & $-3.7$ & $-4.2$ & $-3.7$ \\
\midrule
\multicolumn{2}{l}{\textit{Point-stream feature-noise dose}} & & & \\
& $\alpha = 0.25$ & $-0.3$ & $+0.4$ & $-0.2$ \\
& $\alpha = 0.50$ & $-1.6$ & $+0.7$ & $-0.9$ \\
& $\alpha = 0.75$ & $-2.2$ & $+0.5$ & $-1.6$ \\
& $\alpha = 1.00$ & $-2.2$ & $+0.4$ & $-1.8$ \\
\midrule
\multicolumn{2}{l}{\textit{Image-stream feature-noise dose}} & & & \\
& $\alpha = 0.25$ & $+0.1$ & $-0.5$ & $-0.2$ \\
& $\alpha = 0.50$ & $-1.2$ & $-1.4$ & $-1.4$ \\
& $\alpha = 0.75$ & $-2.1$ & $-3.0$ & $-3.3$ \\
& $\alpha = 1.00$ & $-3.7$ & $-4.2$ & $-3.7$ \\
\bottomrule
\end{tabular}
\caption{Disentangled feature-space corruption on Real-3DQA
($\Delta$EM$_R$ from each model's clean score). These values
underlie Figure~\ref{fig:corruption}b--c.}
\label{tab:corruption_dose}
\end{table}

\noindent\textbf{Point-stream dependence differs across models.} Under point-stream replacement, ATOM degrades with $\alpha$ and loses 2.2 at full replacement, plateauing from $\alpha = 0.75$: input isolation keeps the point pathway's
contribution measurable, and its early plateau is consistent with a small point-stream signal. Chat-Scene
follows the same profile at smaller magnitude ($-1.8$), consistent
with per-object point features carrying some answer-relevant signal.
DSPNet is non-negative at every dose and improves marginally under
full replacement ($+0.4$): under this intervention, its predictions show no measurable reliance on its point-stream features.

\noindent\textbf{Image-stream replacement costs more at full replacement.} At full replacement, where severity is matched by construction, every model loses more from image-stream replacement than from point-stream replacement:
$1.7{\times}$ for ATOM, $2.1{\times}$ for Chat-Scene, and
sign-opposed for DSPNet. At low dose the ordering is not uniform:
ATOM's point-stream damage matches or exceeds its image-stream damage for
$\alpha \le 0.75$, so the severity-matched claim is anchored at full replacement, where it holds for all three systems. The ordering holds for the three architectures tested (input-isolated, fused, and autoregressive), at full replacement, on Real-3DQA.

\paragraph{Input-space corruptions.} Table~\ref{tab:corruption_input} reports corruptions applied to the raw inputs: to the point cloud (random yaw; coordinate jitter, $\sigma = 0.1$\,m; RGB channel drop) and to the posed views (patch shuffle at grids $2{\times}2$--$8{\times}8$; grayscale; view removal). The posed-view corruptions leave the point cloud untouched. Coordinate corruptions do not isolate the point stream: they also shift where image features are sampled and which projections pass the visibility mask. The feature-space sweep above is therefore the stream-specific test. Under both protocols, each model's largest drop comes from a posed-view corruption.

\begin{table}[h]
\centering
\small
\setlength{\tabcolsep}{3pt}
\begin{tabular}{l rrr}
\toprule
Corruption & ATOM & DSPN. & Chat-S. \\
\midrule
\multicolumn{4}{l}{\textit{Point cloud, coordinates}} \\
Random yaw     & $-0.8$ & $+0.1$ & $-0.1$ \\
Coord.\ jitter & $-1.7$ & $\phantom{+}0.0$ & $-1.5$ \\
\midrule
\multicolumn{4}{l}{\textit{Point cloud, color}} \\
RGB channel drop & $-3.1$ & $+0.3$ & $-0.5$ \\
\midrule
\multicolumn{4}{l}{\textit{Posed views}} \\
Patch shuffle $2{\times}2$ & $-1.2$ & $-0.6$ & $-1.6$ \\
Patch shuffle $4{\times}4$ & $-1.1$ & $-1.1$ & $-2.7$ \\
Patch shuffle $6{\times}6$ & $-1.4$ & $-2.4$ & $-2.5$ \\
Patch shuffle $8{\times}8$ & $-2.3$ & $-2.6$ & $-2.6$ \\
Grayscale      & $-0.8$ & $+0.1$ & $-0.9$ \\
Missing views  & $-5.7$ & $-2.8$ & $-0.7$ \\
\bottomrule
\end{tabular}
\caption{Input-space corruption ladder on Real-3DQA ($\Delta$ =
EM$_R$ drop from clean; jitter $\sigma = 0.1$\,m, missing views
keep 5 of 20). Coordinate corruptions also change where image features are sampled (see text).}
\label{tab:corruption_input}
\end{table}

\noindent\textbf{Missing views vs.\ patch shuffle.}
Missing views is the most damaging partial image-stream corruption for ATOM
($-5.7$) and DSPNet ($-2.8$) but only mildly affects Chat-Scene
($-0.7$). The difference is architectural: ATOM and DSPNet pool
features across all views, so dropping 15 of 20 eliminates
coverage of large scene regions; Chat-Scene extracts per-object
features from the views most relevant to each proposal, so the
remaining views still cover most detected objects. Patch shuffle
($-2.7$ at $4{\times}4$), which degrades every view equally, is
Chat-Scene's dominant partial image-stream corruption instead: corruption
profiles are jointly determined by modality content and
architectural inductive bias.

\noindent\textbf{RGB channel drop.}
RGB channel drop produces ATOM's largest input-space $\Delta$ on the point cloud ($-3.1$). This does not contradict the per-type readout, where color questions fall on $U_I$, not $U_P$: zeroing 3 of 6 input channels shifts the input distribution and degrades all PointNet++ features, not only color-related ones. The feature-space sweep (Table~\ref{tab:corruption_dose}) perturbs no input channel and is the cleaner test of point-stream dependence. Chat-Scene is only mildly affected ($-0.5$).

\section*{Appendix K: Qualitative Examples}

Figures~\ref{fig:qualitative} and~\ref{fig:qualitative_2} show sixteen per-sample decompositions from Real-3DQA. In each figure, the first six rows are correct predictions and the last two are errors. In the errors, the prior term is larger than in most correct examples and the visual terms are small. In the correct examples, the largest visual term varies with the question and does not always fall on the human-expected branch.

\begin{figure*}[h]
\centering
\includegraphics[width=\textwidth,height=0.86\textheight,keepaspectratio]{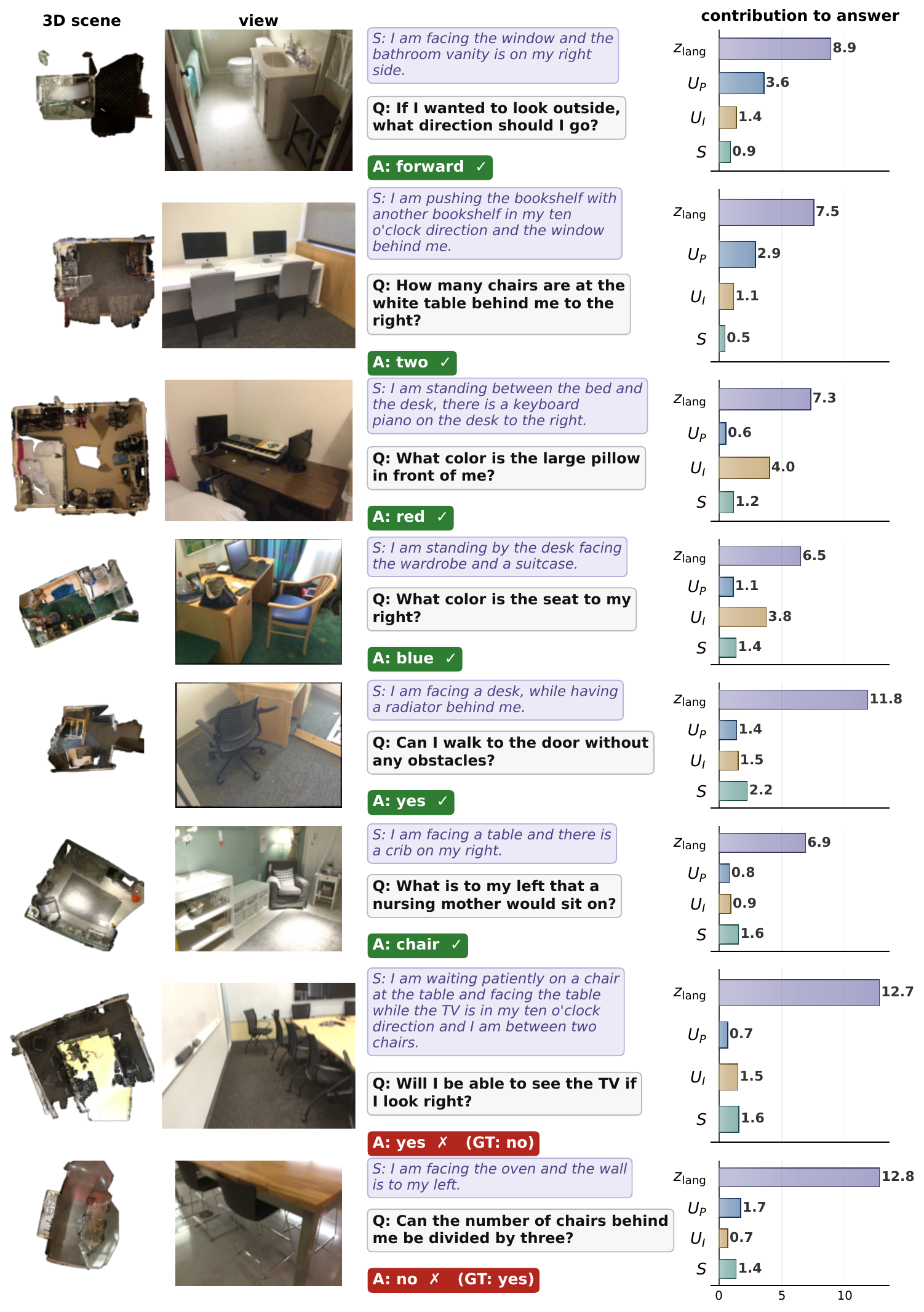}
\caption{Per-sample prediction decomposition on Real-3DQA.
Each row shows the 3D scene, a representative view, the situated
question, the predicted answer, and the centered logit contribution
of each branch to the predicted answer class. Green = correct,
red = incorrect. In the errors, the prior term $z_{\mathrm{lang}}$ is larger than in most correct examples and the visual terms are small.}
\label{fig:qualitative}
\end{figure*}

\begin{figure*}[h]
    \centering
    \includegraphics[width=\textwidth,height=0.86\textheight,keepaspectratio]{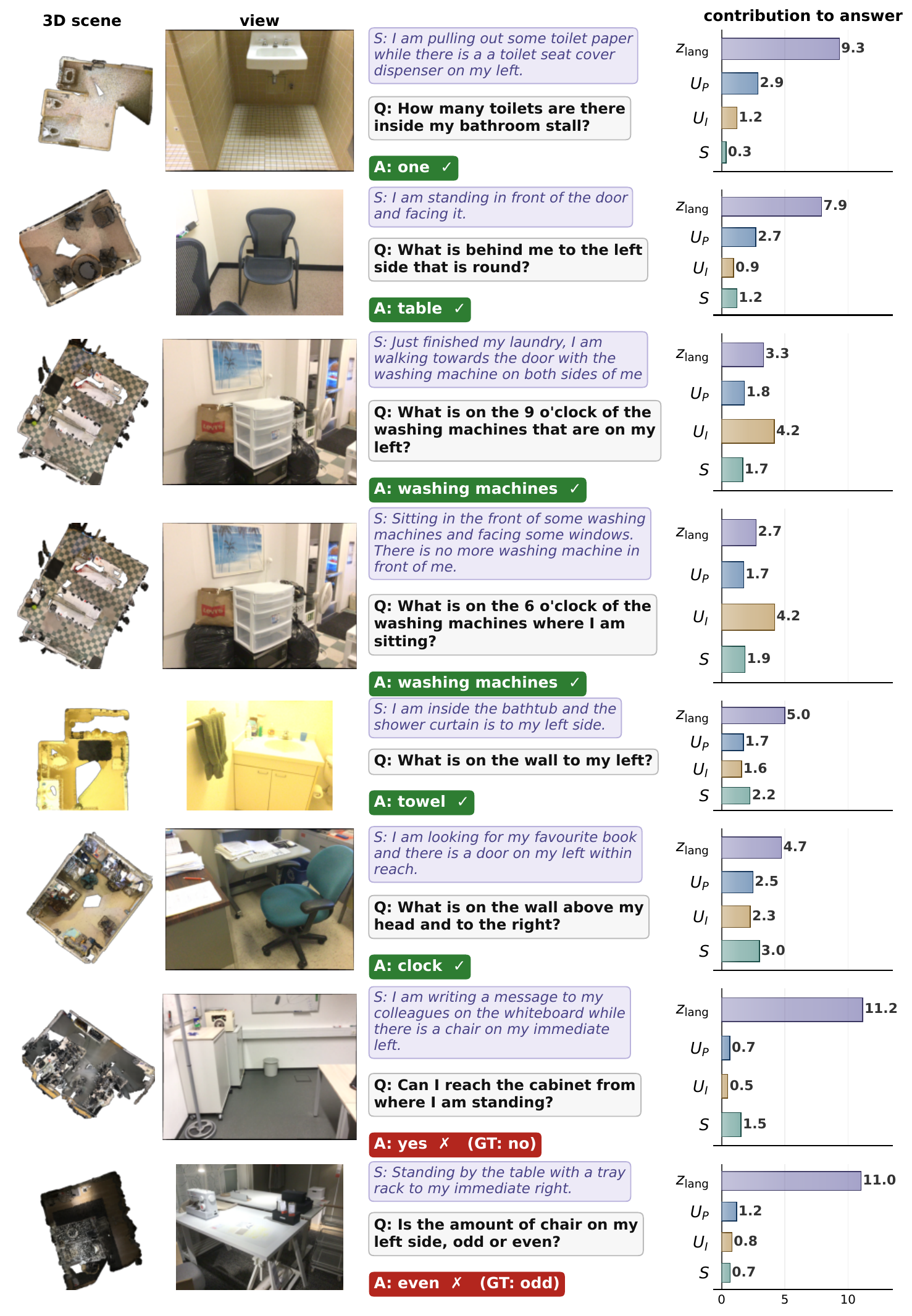}
    \caption{More per-sample decompositions on Real-3DQA, in the same format as Figure~\ref{fig:qualitative}.}
    \label{fig:qualitative_2}
\end{figure*}

\fi

\end{document}